\pdfoutput=1
\documentclass{article}
\usepackage[preprint]{icml2027}
\usepackage[T1]{fontenc}
\usepackage[utf8]{inputenc}
\usepackage{amsmath,amssymb,booktabs,graphicx,microtype,multirow}
\usepackage{float}

\newcommand{\parallelCount}{k+1}
\newcommand{\sequentialCount}{2^k}
\newcommand{\coupledCount}{2T}

\icmltitlerunning{When Does Blocking a Copy Repair Code?}

\begin{document}

\twocolumn[
\icmltitle{When Does Blocking a Copy Repair Code\\in Masked Diffusion Language Models?}

\begin{icmlauthorlist}
\icmlauthor{Chang Wu}{uestc}
\icmlauthor{Junfeng Wu}{uestc}
\icmlauthor{Hengrong Han}{uestc}
\icmlauthor{Rui Zhang}{uestc}
\end{icmlauthorlist}
\icmlaffiliation{uestc}{University of Electronic Science and Technology of China}
\icmlcorrespondingauthor{Chang Wu}{changwu@uestc.edu.cn}

\icmlkeywords{masked diffusion language models, remasking, code repair, inference-time scaling, retained context}
\vskip 0.25in
]

\printAffiliationsAndNotice{}\raggedbottom

\begin{abstract}
A masked diffusion model can confidently restore its own bug after remasking. When does blocking that copy repair code, and when do local edits repay a shorter retry? Choosing positions before penalizing copies gives an exact switch threshold at commitment and tight bounds of $\parallelCount$ parallel or $\sequentialCount$ sequential trajectories for $k$ sites ($\coupledCount$ when penalty coupling shifts one target's priority over $T$ rounds). The parallel bound yields a tuning-free, one-pass two-site fallback evaluated through extraction, public (Base), and augmented (Strict) tests on MBPP and HumanEval across LLaDA, Dream, and Dream-Coder (seven to eight billion parameters). At known sites, 203 of 204 Strict gains come from Strict-passing patches (15 problems), and margins separate problems rather than masks within a problem. At original widths, our 32-call fallback beats full retries by $+3.24$ pp on instruction models and $+4.87$ pp on Dream-Coder, with no clear shift when doubling steps. Under compact retries, non-diagnostic gains span 4 problems with zero reranking headroom, and confidence remasking helps Dream-Coder mainly on empty edit lists. Auditing learned remasking (RemeDi) shows copy inertia persists after training (0.10\%--0.14\% flip rates), pointing DLM repair toward breaking copy lock-in and expanding candidate coverage.
\end{abstract}
\section{Introduction}
Masked diffusion language models (DLMs) fill gaps in parallel~\cite{ref1,ref2}. Remasking a faulty token preserves the context in which the model chose it. That context can make the error easy to reproduce.

\newcommand{\pathPlot}{\includegraphics[width=.98\textwidth]{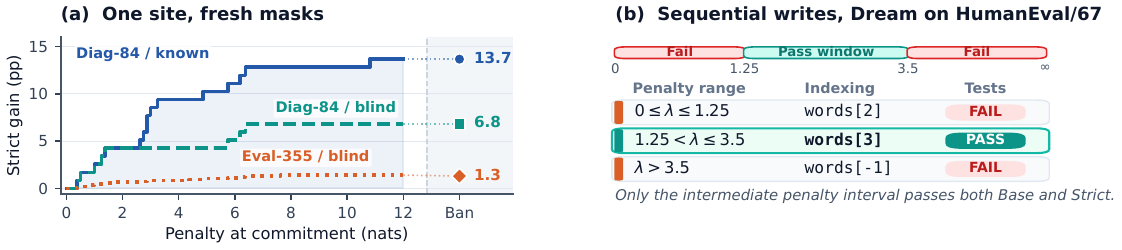}}\newcommand{\diagDrafts}{Diag-84}\newcommand{\evalDrafts}{Eval-355}
\newcommand{\wordAt}[1]{\texttt{words[#1]}}\newcommand{\digitTwo}{2}\newcommand{\digitOne}{1}\newcommand{\digitThree}{3}
In a fruit counter, \wordAt{\digitTwo} is the word \emph{and}. A copy penalty selects the count, \wordAt{\digitThree}, but a stronger one yields \wordAt{-\digitOne} (Fig.~\ref{fig:paths}b). Even the benefit of a complete ban shrinks when the decoder must locate the bug itself (Fig.~\ref{fig:paths}a). Which alternative will win when the decoder finally writes? Will the rest of the program preserve the repair?
\begin{figure*}[t]
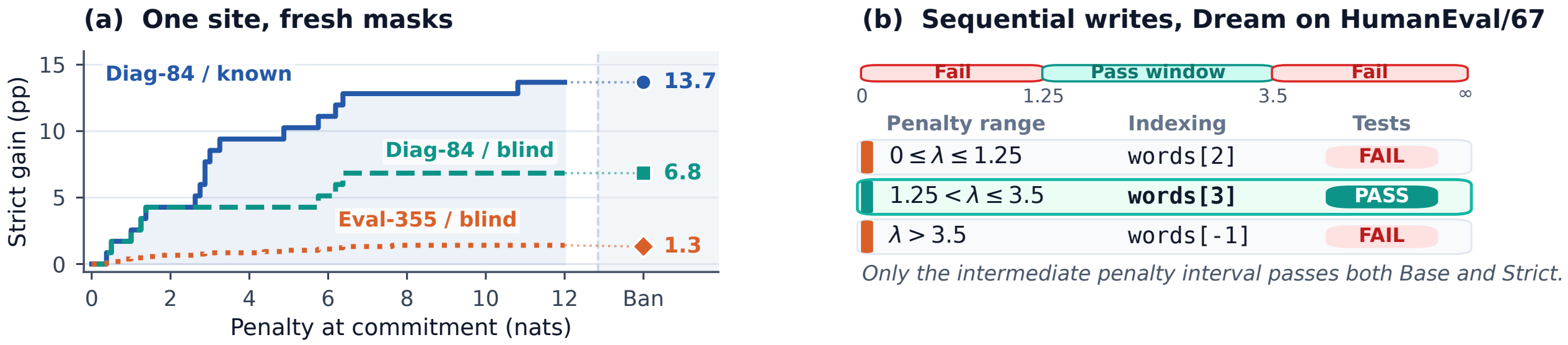

\centering\pathPlot
\caption{\textbf{Copy penalties.} (a) Strict gains over free decoding on fresh masks for \diagDrafts{} (single-token diagnostics, 39 covered) and \evalDrafts{} (covered instruction-model failures). Ban forbids a copy at commitment. (b) On HumanEval/67, weak penalties preserve \wordAt{\digitTwo}. In the middle range, only the digit changes, yielding \wordAt{\digitThree} and passing both suites. Above 3.5 nats, \texttt{[} first becomes \texttt{[-}, lowering the next round's digit margin to 1.375. The digit flips to \texttt{\digitOne}, giving \wordAt{-\digitOne}. For parallel writes see \S\ref{sec:parallel}.}\label{fig:paths}
\end{figure*}

We intervene at \emph{commitment}, when a write becomes final. Distinct trajectories can yield identical code. Different programs can pass the same public tests (Base) yet fail augmented tests (Strict).

\textbf{When does the write change?} Selecting sites first gives an exact switch threshold and tight bounds on parallel and sequential trajectories (Theorem~\digitTwo). Letting the penalty affect selection can change even the round of commitment (Proposition~\ref{prop:coupled}).

\textbf{When does the program improve?} Nearly all diagnostic gains come from sites with a Strict-passing patch. The margin separates easier problems but gives little guidance within a problem or at sites chosen for stability.

\textbf{Can blind repair pay for itself?} We use the parallel bound to enumerate edits in one forward pass. Even an ideal ordering can recover only what the list contains. We compare this ceiling with the cost of freeing calls for editing.
\section{Related Work}\label{sec:related}
DLMs can remask at random~\citep{zhou2026random} or by confidence and sensitivity~\citep{ref9,ref10,ref11}. Parallel writes interact~\citep{ref25}. PURE reopens windows~\citep{park2026pure}, DiVR learns when to regenerate blocks~\citep{ref4} and learned editors revise visible tokens~\citep{ref3,ref6,feng2026}. Tokens often revert~\citep{ref14}. LOCKR detects stable errors from hidden states~\citep{zhao2026lockr}. We fix the decoder and separate where it writes from which token it commits, then follow each change through execution.

In code repair, locating edits costs compute~\citep{ref19}. CaRE controls forward calls~\citep{ref16}. To compare feedback with resampling~\citep{olausson2023,verma2026}, we hold the retry and check cap fixed when adding error text and line priority to editing. Augmented tests expose public-test overfitting~\citep{smith2015overfit}.

\section{Why Does the Error Return?}
\subsection{Setup and Metrics}
\begin{table*}[t]
\centering\caption{\textbf{Experimental Cohorts.} A draft is a model--problem pair. Given means the edit positions are supplied. Both denotes separate known-site and blind experiments. Strict uses only covered drafts.}\label{tab:cohorts}
\small\setlength{\tabcolsep}{4pt}
\begin{tabular}{@{}lrlll@{}}\toprule
Cohort & Drafts & Site & Tests & Selection and overlap\\
\midrule
Syn-Dev & 325 & Given & Base & Injected into passing code. Shares 2 tasks with Real-Dev.\\
Real-Dev & 29 & Given & Base & Natural failures with a verified edit. Subset of Policy-Dev.\\
Lex-89 & 89 & Given & Base & Separate lexical search. Shares 4 drafts with Policy-Dev.\\
Diag-84 & 84 & Both & Base / Strict & Single-token subset of Lex-89. Strict tests cover 39.\\
Policy-Dev & 402 & Blind & Base & Direct edit or retry. No tasks shared with Holdout.\\
Holdout & 678 & Blind & Base & MBPP test and HumanEval. Includes 80 from Diag-84.\\
Eval-355 & 355 & Blind & Strict & Covered Holdout subset. Shares 36 drafts with Diag-84.\\
Transfer-259 & 259 & Blind & Strict & Dream-Coder failures. Shares 186 tasks with Eval-355 and 26 with Diag-84.\\
\bottomrule\end{tabular}
\end{table*}
We study LLaDA-8B-Instruct and Dream-v0-Instruct-7B on MBPP~\cite{ref22} and HumanEval~\cite{ref23}. We also evaluate Dream-Coder-v0-Base-7B~\citep{xie2025dreamcoder}. LLaDA predicts at the masked position. In both Dream models we use the logits one position earlier. Base requires passing all public tests. Only public outcomes guide search. On problems covered by EvalPlus~\cite{ref24}, Strict requires the same program to pass both suites.

We ask two questions on different samples (Table~\ref{tab:cohorts}). The \emph{diagnostic} sample requires a known one-token edit that passes Base. For \emph{blind repair}, we start with all covered public failures, without supplying a site or requiring such an edit. We call the instruction-model failures Eval and the Dream-Coder failures Transfer. These samples overlap in problems.

\subsection{How Much Does a Known Location Buy?}
On passing programs, remasking a single token that we deliberately corrupted restores every program in one step (LLaDA 151/151 and Dream 174/174). On natural failures, a lexical search supplies a passing edit. Remasking only the exact differing positions rarely restores a passing program (LLaDA 0/18 and Dream 1/11), in one step or with a 32-step budget. A larger search yields just 5/89 one-step recoveries. Surrounding code contradicts the injected error but was generated alongside the natural error.

\subsection{What Does the Context Favor?}
For each passing single-lexeme edit, we mask all positions $\mathcal S$ where draft and patch differ. Of the other code positions $\mathcal C\setminus\mathcal S$, we keep a fraction $r$ visible, chosen uniformly at random, and mask the rest. We fix the prompt, non-code text and sequence length. On this input $z_r$, one forward pass compares each original token $y_i$ with its replacement $y_i^+$.
\begin{equation}\label{eq:contextgap}
D(r)=\frac{1}{|\mathcal S|}\sum_{i\in\mathcal S}
\log\frac{P_\theta(y_i\mid z_r)}{P_\theta(y_i^+\mid z_r)} .
\end{equation}
Positive values favor the original choice. The patch supplies one passing alternative among potentially many. For multi-token edits, $D$ averages sitewise log ratios and does not estimate a joint probability.

On the larger lexical sample the mean gap rises at every visibility level $r$. From zero to full visibility it grows by 6.98 nats for LLaDA and 6.22 for Dream. A random quarter of the context accounts for 70.1\% and 67.5\% of these increases (Table~\ref{tab:context}). Shuffling the full context cuts the gap by 8.94 and 7.38 nats, respectively. Shuffling changes syntax and meaning together.

\newcounter{paperprop}
\refstepcounter{paperprop}\label{prop:balance}
\paragraph{Does it matter which tokens are visible?}\label{sec:pair}
Matching individual and pairwise visibility across masks still lets the number of visible tokens vary (Theorem~1, Appendix~\ref{app:pair}). We therefore fix that count and choose one block from each of three pairs, matched in size within pairs. On the eight resulting masks, a parity contrast gives the exact error of the best pairwise fit (Proposition~\ref{prop:balance}, Appendix~\ref{app:cube}). At quarter visibility this residual averages just 0.118 and 0.168 nats. The large shift with visibility can coexist with small higher-order effects at a fixed count.

\paragraph{Which token wins?}
Let $h$ count non-original tokens with strictly higher initial logits than the patch. Penalizing the original by $\lambda$ makes the patch a maximizer exactly when $h=0$ and $D\le\lambda$. On the diagnostic sample, raising visibility from zero to full favors the error ($D\le4$ falls from 59 to 16 drafts) but removes distractors ($h=0$ rises from 5 to 42). The number meeting both rises from 2 to 14. This one-step test uses initial logits and allows ties. In multistep decoding, other writes can change the ranking before the target is committed.

\begin{figure*}[t]
\centering\includegraphics[width=.95\textwidth]{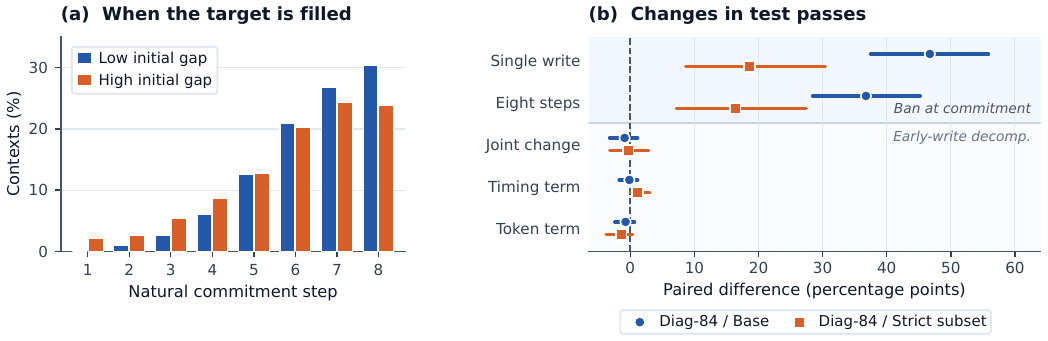}
\caption{\textbf{Commitment on extreme masks.} (a) Natural commitment-step distributions over 336 extreme pairs (672 Base and 312 covered Strict trials, distinct from the 2,688-mask analysis). (b) Single write compares the best alternative with the natural winner inserted alone. Eight steps compares their completed decodes. Joint change moves the write to round one and substitutes the initial winner. Timing and token terms average each change over both levels of the other. Bars show problem-level 95\% intervals.}\label{fig:time}

\end{figure*}

\section{From Preference to Executed Repair}
\subsection{Intervening at Commitment}\label{sec:commit}
For each diagnostic draft we form four groups of eight masks as above. Within each group we pair the lowest and highest initial gaps (Fig.~\ref{fig:time}). Free decoding spreads open slots evenly over eight rounds, with extras first. Each round recomputes greedy predictions and commits the most confident positions in parallel. The target competes for a slot like any other position.

Across 336 pairs, moving from high to low gap changes initial copying by $-12.80$ percentage points (pp) but Base success by only $+0.60\;[-1.56, 2.81]$ pp. Initial scores can be stale by the time the target is written (mean round 6.28). We therefore intervene at commitment.
\paragraph{Theorem 2 (penalty trajectories).}\label{thm:paths}
Consider deterministic, irrevocable writes. At each round, select positions first, then subtract $\lambda\geq0$ from each designated original token's logit. Ties retain the unmodified winner. Only committed tokens carry information to later rounds. For one target let $C$ indicate a natural copy and $M$ be the original logit minus the largest alternative logit when the target is selected. Write $Y_\lambda$ for any deterministic outcome and $Y_\infty$ for its value under a ban. Then
\[
 Y_\lambda-Y_0=\mathbf1\{C=1,M<\lambda\}(Y_\infty-Y_0).
\]
With $k$ targets, one shared penalty gives at most $k+1$ write trajectories in a parallel update and at most $2^k$ in sequential decoding. Both bounds are tight.

\emph{Proof sketch.} With one target, all penalties induce the same history until selection. An original winner can switch only to the strongest alternative. Once that choice is made the suffix is fixed. With $d$ targets selected together, their sorted margins split a penalty interval into at most $d+1$ pieces. Later margins may depend on earlier writes, so one site per round can double the number of pieces each time. Distinct parallel thresholds or successive binary splits attain the bounds (Appendix~\ref{app:dose}).

\paragraph{What the threshold tells us.}
Conditional on a natural copy, $M$ tells us exactly when the history diverges. It says nothing about the sign of $U=Y_\infty-Y_0$. For a binary test outcome, two histories can give the same $U=0$ because both programs pass, both fail, or extraction removes the changed text. We measure $U$ separately for Base and Strict.

\paragraph{Why selection order matters.}
Penalizing before selecting positions by confidence can delay a site that still copies. At $\lambda=2$ selection changes on 219 of 504 fresh site--mask pairs and the fixed-order program prediction fails on 22.

\refstepcounter{paperprop}\label{prop:coupled}
\paragraph{Proposition \thepaperprop\ (coupled priority).}
Fix $T$ rounds with quotas exhausting all open positions. At a given history only one target's priority and greedy write may depend directly on $\lambda\ge0$, through penalizing its original logit. All other positions have a fixed relative order and writes. With deterministic top-quota selection, fixed tie rules and only committed tokens carried forward, there are at most $2T$ write histories. This bound is tight.

Before the target enters, all surviving histories agree. Its entry round fixes its companions and its token fixes the suffix. With logistic confidence $\sigma(|M-\lambda|)$, a binary target can enter in any round with either token (Appendix~\ref{app:tight}). Under coupled priority across six doses in eight rounds, 313/504 pairs yield more than two histories but only 44/504 yield more than two extracted programs. The bound of 16 covers histories over all penalties.

\paragraph{Timing and token identity.}
Figure~\ref{fig:time}b compares the strongest alternative with the natural winner. We first insert each alone into the draft and then complete all open positions. Completion erases 91 of 364 single-write Base passes and adds 18, leaving 291. The completed intervention gains $+16.35\;[7.19, 27.43]$ Strict pp. Advancing the natural write to round one, changing to the initial winner, or doing both has little effect (Appendix~\ref{app:blindprotocol}). What matters here is which alternative wins at commitment.

\subsection{Which Bans Repair the Program?}
\paragraph{Selection for repairability.}
Across all 2,688 diagnostic masks, a ban raises Base success from 6.77\% to 41.89\%. The 39 covered drafts span 35 problems. On their 1,248 masks, the Strict change is $+16.03\;[6.83, 27.31]$ percentage points (Table~\ref{tab:patch}). These trials repeatedly probe the same errors.

\begin{table}[H]
\centering\caption{\textbf{Where the gains occur.} Cube uses fixed-count masks. We split by screening patch validity. $n$ counts masks. Base and Strict changes are in pp. Free and Ban give Strict rates (\%). W/L counts Strict gains and harms.}\label{tab:patch}
\footnotesize\setlength{\tabcolsep}{2.2pt}
\begin{tabular}{@{}llrrrrrr@{}}\toprule
Masks & Patch & $n$ & $\Delta$Base & Free & Ban & $\Delta$Strict & W/L\\
\midrule
Cube & Strict & 544 & $+36.58$ & 12.13 & 48.71 & $+36.58$ & 203/4\\
Cube & Base only & 704 & $+40.06$ & 4.55 & 4.69 & $+0.14$ & 1/0\\
\midrule
Fresh & Strict & 51 & $+31.37$ & 11.76 & 43.14 & $+31.37$ & 16/0\\
Fresh & Base only & 66 & $+42.42$ & 4.55 & 4.55 & $0.00$ & 0/0\\
\bottomrule\end{tabular}
\end{table}
Only 17 screening patches pass Strict. Those drafts account for 203 of 204 Strict wins, spread over 15 problems. The three most productive problems supply 95 wins. On fresh masks the same stratum supplies 16 of 16 wins. The 22 other patches pass only Base at the primary limit. Screening therefore selects a particularly favorable setting for a ban. Patch validity is an outcome we learn afterward, unavailable to a blind editor.

Among Strict wins on the full mask groups, 134 reproduce the patch, 28 use another single-token fix and 42 change multiple tokens. Only 12 of those 42 show extra lexical changes across arms. Both arms can rewrite the same context, so comparing final code to the draft alone cannot show which edits the ban caused.

\begin{figure*}[t]
\centering\includegraphics[width=.96\textwidth]{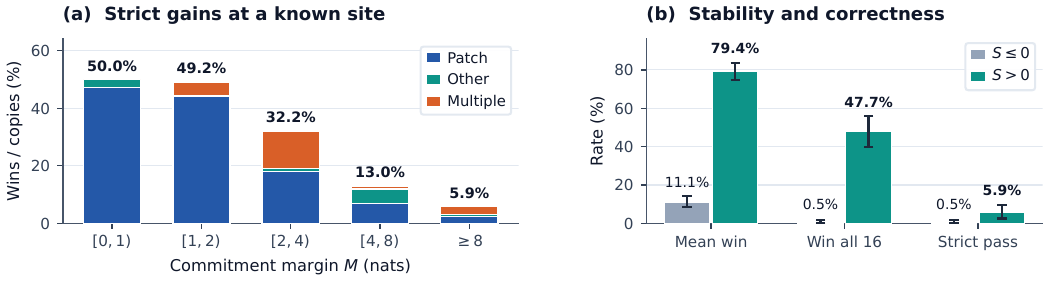}
\caption{\textbf{Two limits of logit margins.} (a) Strict gains per natural copy on covered diagnostic masks. Colors separate patch reproduction, other single-site repairs and multiple changes relative to the draft. (b) At 351 blind Eval-355 proposals, a positive stability score predicts repeated wins under 16 new masks much better than it predicts Strict success. Bars show problem-level 95\% intervals.}\label{fig:decision}
\end{figure*}

\paragraph{From $D$ to $M$ to $U$.}
On 1,062 natural copies across 33 covered problems, Spearman correlations are $0.615$ for $D$ and $M$ and $-0.353$ for $M$ and Strict utility $U$. Win rates fall across five margin bins (Fig.~\ref{fig:decision}a). Even in the lowest, half the copies yield no gain. Hitting a patch token need not give a Strict pass (Appendix~\ref{app:blindprotocol}).

We predict Strict wins with five folds holding out entire problems. Pair-weighted within-fold AUROC and Brier score are 0.500 and 0.1606 for the training prior, 0.791 and 0.1423 for $M$, and 0.754 and 0.1367 for $D$. Thus $M$ ranks better and $D$ has lower probability error. Within the 11 mixed-outcome problems, ranking lower $M$ first gives AUROC 0.527 by problem and 0.534 by pair. At Eval sites chosen for stability (\S\ref{sec:edit}), $M$ gives 0.268 and 0.0173 against the prior's 0.500 and 0.0171 (15 wins in 872 copies). Here only 4 problems yield a win. Changing the locator changes the ranking, with no Brier improvement over the prior (Appendix~\ref{app:blindprotocol}).

\subsection{What Changes Without the Site?}
We randomly partition code positions into four groups and show one per mask, hiding each site in three fresh masks. We pair free decoding with a ban on each input. On the diagnostic sample the known site changes $228/252$ (90.48\%) write histories and 225 programs. The blind locator's first choice (\S\ref{sec:edit}) changes $197/252$ (78.17\%) histories and 197 programs. Net Base gains per changed history fall from $86/228$ (37.72\%) to $30/197$ (15.23\%). Strict gains fall from $+13.68\;[4.76, 25.00]$ to $+6.84\;[0.00, 15.38]$ pp.

The locator finds 20/84 screened positions. These hits supply 28 of 30 net new Base passes. On misses, the known site still yields 58 net gains. A random site changes Base by $-2.38\;[-5.68, 0.40]$ pp.

The known and blind-selected sites can fall into different masked groups. On 207 shared masks, the known site wins 45 and loses 5 Base comparisons. Only 3 problems separate them on Strict. Direct runs at $\lambda=2$ match the decoupled threshold prediction on all 1,389 available cases, confirming the write mechanism even where blind repair fails.

On Eval the blind Strict change is $+1.31\;[0.09, 2.97]$ pp. Excluding all diagnostic problems leaves 302 drafts on 200 problems (Eval-302), with $+0.88\,[-0.22, 2.57]$ pp ($p=0.500$) and 2 problem wins against 1 loss. This attenuation motivates testing a limited search over alternatives.

\section{Blind Repair Under a Call Budget}
\subsection{Which Edits Are Stable?}\label{sec:edit}
To locate edits without a given site, we draw two independent partitions of the code positions, one into four groups and one into two. Each call masks one group and retains its complement, giving every site two views in six calls. At site $i$ we penalize the original $y_i$ by two nats and score each replacement $v$ by the smaller of its two winning margins.
\begin{table*}[t]
\centering\caption{\textbf{Low-budget repair over eight draws.} Caps give calls/checks. Blocks separate single retries, short retries, local policies and repeated regeneration. Calls and public checks are realized means. Percentages score the first public pass.}\label{tab:budget}
\small\setlength{\tabcolsep}{3.5pt}
\begin{tabular}{@{}lrrrrrrrrrr@{}}\toprule
 & & \multicolumn{3}{c}{Eval-355} & \multicolumn{3}{c}{Eval-302} & \multicolumn{3}{c}{Transfer-259}\\
\cmidrule(lr){3-5}\cmidrule(lr){6-8}\cmidrule(lr){9-11}
Policy & Caps & Calls & Checks & Strict \% & Calls & Checks & Strict \% & Calls & Checks & Strict \%\\
\midrule
G26 & 26/1 & 26.00 & 1.00 & 8.94 & 26.00 & 1.00 & 9.19 & 26.00 & 1.00 & 14.77\\
G32 & 32/1 & 32.00 & 1.00 & 8.66 & 32.00 & 1.00 & 8.61 & 32.00 & 1.00 & 18.63\\
\midrule
$2\times16$ & 32/2 & 30.87 & 1.93 & 5.85 & 30.93 & 1.93 & 5.30 & 30.30 & 1.89 & 11.00\\
\midrule
P2 & 30/3 & 29.54 & 2.55 & 11.69 & 29.54 & 2.57 & 10.84 & 28.89 & 1.62 & 18.44\\
Joint-Top2 & 30/3 & 29.54 & 2.72 & 11.13 & 29.54 & 2.74 & 10.18 & 28.89 & 1.77 & 18.73\\
Single-Site-2 & 30/3 & 29.54 & 2.72 & 10.85 & 29.54 & 2.74 & 9.85 & 28.89 & 1.72 & 18.82\\
Gated-P2 & 32/3 & 29.57 & 2.54 & 11.69 & 29.57 & 2.56 & 10.84 & 30.55 & 1.48 & 19.26\\
Assert-gated & 32/3 & 30.16 & 2.17 & 11.16 & 30.18 & 2.18 & 10.51 & 31.35 & 1.29 & 19.50\\
\midrule
Multi-G26 & 78/3 & 71.68 & 2.76 & 11.02 & 71.74 & 2.76 & 10.97 & 68.09 & 2.62 & 17.66\\
Multi-G32 & 96/3 & 88.38 & 2.76 & 10.67 & 88.42 & 2.76 & 10.31 & 80.40 & 2.51 & 22.39\\
\bottomrule\end{tabular}
\end{table*}
\begin{equation}\label{eq:stability}
 S(i,v)=\min_j\left[\ell_j(v)-\max_{b\ne v}\{\ell_j(b)-2\mathbf1\{b=y_i\}\}\right].
\end{equation}
Here $\ell_j$ gives the logits at site $i$ in view $j$. Equation~\ref{eq:stability} compares $v$ with all competitors. We propose only the top eight non-original tokens per view, excluding the mask. We rank by $S$, check syntax and discard duplicate or unchanged programs (Appendix~\ref{app:blindprotocol}).

\paragraph{Exact stability radius.}
In both views, $v$ wins uniquely under every additive logit perturbation of sup norm at most $\epsilon$ if and only if $S>2\epsilon$. The worst margin drops by exactly $2\epsilon$ if we lower $v$'s logit and raise its closest rival's by $\epsilon$ each. No perturbation can reduce it further. Positive $S$ ensures top non-original rank in both views but gives no guarantee on a new mask or a test.

\subsection{The Cost of a Shorter Retry}
G$n$ regenerates the entire response from the prompt in $n$ steps. Let $G$ and $B$ indicate Strict success of G26 and G32 on paired noise. Reserving six calls for edits costs $c=\mathbb E[B-G]$. The sign of $c$ is empirical.

Try G26 and stop on a Base pass ($P=1$). Otherwise, test edits of the initial draft until one passes Base. Let $J$ indicate whether this first passing edit also passes Strict, with $J$ set to zero if no edit passes Base. Since Strict implies Base ($G\le P$), the policy's Strict indicator is $G+(1-P)J$. Its expected gain over the longer retry is
\begin{equation}\label{eq:mainroute}
 \mathbb E[(1-P)J]-c .
\end{equation}
The recovery term is nonnegative by construction. A Base-only success can still prevent a later Strict pass.

\paragraph{How much could better ordering recover?}
Let $H$ indicate that the proposed list contains at least one Strict pass. Any ordering has $J\le H$. An oracle could put a Strict pass first whenever one exists. Thus the largest possible gain over G32 with this list and retry gate is
\[
 \underbrace{\mathbb E[(1-P)H]}_{\text{reachable Strict passes}}-c .
\]
This oracle uses hidden labels. Its advantage over Eq.~\eqref{eq:mainroute} is $\mathbb E[(1-P)(H-J)]$. A negative ceiling rules out any gain from editing over the longer retry with this list and gate.

\subsection{Two Sites, One Joint Forward Pass}\label{sec:parallel}
Our policy, P2-Sweep (P2), edits only after a failed G26. We partition the draft's code positions into three groups and mask each in turn, giving one view per site in three calls. We open only the first two distinct sites in the ranked list of eligible proposals and run one deterministic joint forward pass. As the shared penalty rises, sites that initially copy the draft switch in increasing order of their joint original-token margins. We test each eligible program once and stop at the first public pass.

\paragraph{Why two extra checks suffice.}
By Theorem~2, $k$ sites yield at most $k+1$ parallel outputs. If all $k$ sites initially copy the draft, the unmodified output is the known failure. Otherwise at most $k-1$ sites can switch. Either way at most $k$ new programs require checking. With $k=2$, P2 uses at most 30 calls (retry, three probes and one joint pass) and three public checks, without tuning a penalty grid. Sequential search can reach more outputs but needs up to three edit-stage calls to reevaluate branches.

\section{What Limits Blind Repair?}
\subsection{Evaluation Protocol}\label{sec:exp}
Each initial failure receives eight paired draws. Policies share the draft and retry noise. P2's sites and list are deterministic for each draft. We count one sequence per model call and one program per public check. Search stops at the first Base pass. Strict outcomes never enter search.

\paragraph{Which problems are new?}
Of 232 problems in Eval, 32 also occur in the diagnostics. Eval-302 removes them. Transfer shares 186 problems with Eval and 26 with the diagnostics. Transfer-73 excludes all Eval problems and has no diagnostic overlap. No evaluation problem appears in the development sample.

\paragraph{Two distinct budgets.}
Our low-cost comparison allows 32 calls (Table~\ref{tab:budget}). For $m$ tokens in the draft crop the retry generates $\max(32,m+12)$ response slots at temperature 0.2. These retries regenerate the whole answer on a much shorter schedule than initial generation. We separately restore the initial response width and compare 32- and 64-call budgets at fixed width (\S\ref{sec:width}).

Pointwise 95\% intervals use 20,000 percentile bootstrap resamples, stratified by benchmark with both models and all draws clustered by problem. For bidirectional contrasts we flip problem totals under sign exchangeability. For routing rules we use exact paired sign tests excluding ties. Appendix~\ref{app:controls} gives the Holm families. Repeated draws reduce noise without adding problems.

\begin{figure*}[t]
\centering\includegraphics[width=.98\textwidth]{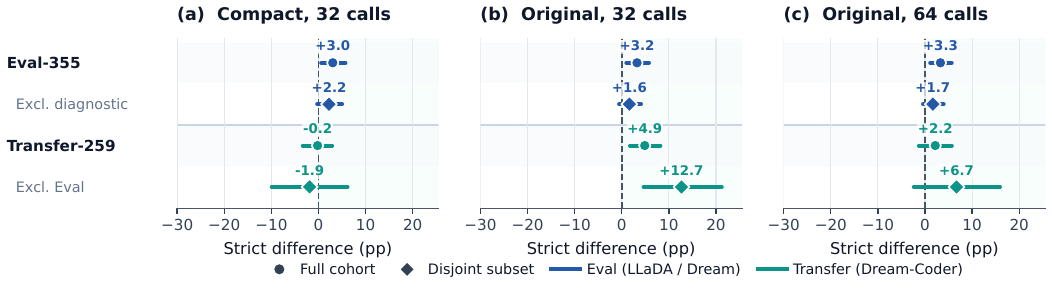}
\caption{\textbf{Does editing pay for the shorter retry?} Strict differences between a retry followed by P2 on public failure and a retry using the full step budget. Panels (a) and (b) change the response width at fixed step count. Panels (b) and (c) change the step budget at fixed width. Intervals cluster by problem. Each indented row is a subset of the preceding sample.}\label{fig:transfer}
\end{figure*}

\subsection{Can Better Ranking Rescue Blind Edits?}
\paragraph{Stability versus correctness.}
Edits with positive stability scores win 79.4\% of fresh-mask contests versus 11.1\% for the rest. Yet only 9/153 positive-scoring edits pass Strict, including 5/74 of those that win all 16 contests (Fig.~\ref{fig:decision}b). Stability can certify a consistent mistake.

\paragraph{Changing the list.}
We compare P2 with two controls sharing G26, sites, joint logits, syntax filters and the two-check cap on edits. Joint-Top2 ranks valid pairs by summed unpenalized logits. Single-Site-2 changes one site at a time. Only 12.4\% of ordered P2 lists on Eval match Joint-Top2. Yet the entire Strict difference between them comes from Dream on MBPP problems 87 and 312 (Table~\ref{tab:core}). Neither comparison establishes superiority.

\begin{table}[H]
\centering\caption{\textbf{P2 minus comparator.} Strict differences in pp and problem wins/losses/ties on eight draws. Reverse tests the identical list in reverse order.}\label{tab:core}
\small\setlength{\tabcolsep}{3pt}
\begin{tabular}{@{}llrr@{}}\toprule
Sample & Comparator & $\Delta$ & W/L/T\\
\midrule
Eval-355 & G32 & $+3.03$ & 25/15/192\\
Eval-355 & Joint-Top2 & $+0.56$ & 2/0/230\\
Eval-355 & Single-Site-2 & $+0.85$ & 3/0/229\\
Eval-355 & Reverse & $0.00$ & 0/0/232\\
\midrule
Transfer-259 & G32 & $-0.19$ & 18/21/220\\
Transfer-259 & Joint-Top2 & $-0.29$ & 0/1/258\\
Transfer-259 & Single-Site-2 & $-0.39$ & 0/1/258\\
Transfer-259 & Reverse & $-0.34$ & 0/1/258\\
\bottomrule\end{tabular}
\end{table}
\paragraph{Changing only the order.}
Reversing a reached pair changes Strict exactly when both candidates pass Base but just one passes Strict. Reversal changes 0 Strict outcomes on Eval and 7 on Transfer. All changes favor reversal on HumanEval/0. To separate content from order across policies, we also average each list over its two orders. The resulting P2 advantage over Joint-Top2 on Eval is $+0.70$ pp. Using each policy's own order contributes $-0.14$ pp to the comparison. The small gap comes from which programs are available.

\paragraph{A ceiling on reranking.}
On Eval-302, 7 of 302 lists contain any Strict pass. Following G26, P2 captures all 40 reachable gains. They come from 4 problems, with 16 gains from one problem alone. Better ordering cannot help on these draws. A more promising target is to propose a passing candidate on more problems.

\subsection{What Does the Retry Give Up?}
\begin{table}[t]
\centering\caption{\textbf{Strict decomposition (pp).} Short is G26 minus G32. Local is P2 minus G26. Net sums both before rounding. Added successes/tasks and yield per 100 extra checks refer to Local. Coder denotes Dream-Coder.}\label{tab:model}
\small\setlength{\tabcolsep}{3pt}
\begin{tabular}{@{}lrrrrr@{}}\toprule
Model & Short & Local & Net & Added & Yield\\
\midrule
LLaDA & $-0.36$ & $+2.25$ & $+1.90$ & 38/5 & 1.46\\
Dream & $+1.22$ & $+3.47$ & $+4.69$ & 40/5 & 2.21\\
Coder & $-3.86$ & $+3.67$ & $-0.19$ & 76/12 & 5.91\\
\bottomrule\end{tabular}
\end{table}
\begin{table*}[t]
\centering\caption{\textbf{Feedback and remasking over eight paired draws.} All rows use the original response tokens. Calls and public checks are means per draft and draw. FB gives the initial public error to the indicated stage. Conf-Q and Conf-S follow a failed G26 under the same call and check caps as P2.}\label{tab:snapshot}
\small\setlength{\tabcolsep}{8pt}
\begin{tabular}{@{}lrrrrrr@{}}\toprule
 & \multicolumn{3}{c}{Eval-355} & \multicolumn{3}{c}{Transfer-259}\\
\cmidrule(lr){2-4}\cmidrule(lr){5-7}
Policy & Calls & Checks & Strict \% & Calls & Checks & Strict \%\\
\midrule
G32 & 32.00 & 1.00 & 8.66 & 32.00 & 1.00 & 18.63\\
G26 & 26.00 & 1.00 & 8.94 & 26.00 & 1.00 & 14.77\\
P2 & 29.54 & 2.55 & 11.69 & 28.89 & 1.62 & 18.44\\
\midrule
G32-FB & 32.00 & 1.00 & 7.46 & 32.00 & 1.00 & 18.34\\
G26 + FB-P2 & 29.54 & 2.59 & 11.97 & 28.88 & 1.62 & 18.05\\
G26-FB + FB-P2 & 29.66 & 2.64 & 9.75 & 28.85 & 1.61 & 17.33\\
G26 + FB-S2 & 28.67 & 2.72 & 11.13 & 28.47 & 1.75 & 18.44\\
\midrule
Conf-Remask-32 & 20.40 & 1.00 & 0.85 & 19.95 & 1.00 & 13.32\\
Rand-Remask-50 & 26.98 & 1.00 & 0.92 & 25.57 & 1.00 & 7.92\\
Perturb-Fallback & 29.55 & 1.89 & 9.23 & 29.29 & 1.82 & 15.88\\
\midrule
G26 + Conf-Q & 29.55 & 2.77 & 9.44 & 29.23 & 2.58 & 20.90\\
G26 + Conf-S & 29.55 & 2.78 & 9.23 & 29.26 & 2.63 & 18.00\\
\bottomrule\end{tabular}
\end{table*}
On Eval, P2 gains $+3.03\,[0.57, 5.74]$ pp over G32. The pointwise interval excludes zero but the comparison does not survive Holm correction (adjusted $p=0.1862$). The net changes are $+2.24\,[-0.28, 5.01]$ pp on Eval-302 and $-0.19\,[-3.33, 2.90]$ pp on Transfer. Local search recovers 1.77, 1.05 and 5.91 Strict passes per 100 extra checks, respectively. Recovery after an identical retry is nonnegative by design. We report its magnitude without a two-sided test.

The sign of the retry cost matters (Table~\ref{tab:model}). On Dream, G26 itself scores $+1.22\,[-1.82, 4.51]$ pp above G32, with an interval spanning zero. On Dream-Coder, shortening the retry loses 80 net Strict passes and editing recovers 76. With compact retries on Transfer-73, even the oracle order could recover at most 48 against a loss of 52. The ceiling is $-0.68\,[-9.08, 7.71]$ pp on these draws. No ordering beats the full retry on these draws. The interval leaves substantial uncertainty on new problems.

\paragraph{Can the initial error guide routing?}
Our primary gate uses G32 for empty or syntactically invalid drafts and P2 for the rest. A secondary gate uses P2 only for assertion failures. We fixed both rules after inspecting outcomes on these problems, so they are exploratory. The primary gate sends only 4 Eval-302 drafts to G32. It changes Strict by $+2.24\,[-0.28, 5.01]$ pp ($p=0.3771$) there and $-0.51\,[-3.77, 3.25]$ pp ($p=0.2188$) on Transfer-73. Neither result establishes a net benefit. Appendix~\ref{app:controls} separates this analysis from a rule chosen on disjoint development problems.

\paragraph{What does one check cost?}
Two 16-step retries share the call cap. By contrast, Multi-G26 and Multi-G32 each try up to three complete retries, matching P2's check cap but allowing more calls. On Transfer, Multi-G32 uses 80.40 calls on average and leads P2 by $+3.96\,[0.72, 7.24]$ pp. Equal check caps can conceal very different generation costs.

\subsection{Feedback and Remasking}\label{sec:fb}
\paragraph{Does a failure message locate the bug?}
None of the 76 diagnostic assertion failures reports a function frame, and only 3/84 messages identify the edited line. Six-call blind and message-based probes locate the verified site on 20 and 19 drafts (best three-call variant: 21). With G26 fixed, adding error text and line priority to P2 changes Strict by $+0.28\,[-0.57, 1.18]$ pp on Eval and $-0.39\,[-1.16, 0.00]$ pp on Transfer, giving no clear evidence of a better edit list (Appendix~\ref{app:feedback}).

\paragraph{Matching both caps.}
Conf-Remask-32 scores the draft once and refills its weakest quarter; Rand-Remask-50 refills a random half (one check each). Perturb-Fallback reopens a short window around a low-probability token. Under P2's caps (at most 30 calls, three checks), Conf-Q follows a failed G26 by refilling the weakest quarter in two steps, then one step on failure. Conf-Q minus P2 is $-2.25\,[-4.11, -0.77]$ pp on Eval and $+2.46\,[0.39, 4.68]$ pp on Transfer (neither survives Holm correction), with more checks on both samples (Table~\ref{tab:snapshot}).

\paragraph{When the list is empty.}
On Transfer, 47 of Conf-Q's 51 net gains over P2 occur where P2 has no eligible edit. An exploratory rule (devised after seeing this split) spends two extra calls only on an empty list to score the draft and refill its weakest quarter in one pass, adding 42 Strict passes on 8 Transfer problems and 0 on Eval ($+1.83\,[-1.64, 5.31]$ pp vs.\ G32; Appendix~\ref{app:remask}).

\paragraph{Raw tokens or extracted code?}
On Transfer, reconstructing editable tokens from extracted code drops 67 drafts and alters 105 crops. Using raw response tokens raises Conf-Remask-32 from 9.60\% to 13.32\% Strict ($+3.72$ pp: 63 passes on missing inputs and 14 on changed crops; Appendix~\ref{app:remask}).

\paragraph{Does learned remasking break copy inertia?}
We also audit two learned remasking checkpoints, RemeDi-Instruct and RemeDi-RL~\citep{ref3}, on 224 EvalPlus-covered MBPP test tasks at fixed learned position scores (Appendix~\ref{app:remask}). Although reopening triggers on every task (24,549 and 40,352 re-reveals), only 34 (0.14\%) and 40 (0.10\%) flip the token. On the 115 and 104 completions that fail Strict without reopening, reopening alters extracted code on 9 and 16 tasks, repairing 1 and 3 while breaking 0 and 1 ($+0.45\,[0.00, 1.34]$ and $+0.89\,[-0.89, 2.68]$ pp overall). Because these runs use different prompts and block budgets, they serve as within-checkpoint mechanism controls rather than budget-matched rankings against P2.

\subsection{Longer Retries at Fixed Width}\label{sec:width}
Restoring 192 response slots for Dream-Coder and 256 or 512 for instruction models shifts Transfer G32 by $-14.91$ pp and Dream G26 minus G32 to $-1.13\,[-3.82, 1.13]$ pp (spanning zero at both widths). Holding width fixed, we pair G26+P2 vs.\ G32 and G58+P2 vs.\ G64 with shared retry noise (Fig.~\ref{fig:transfer}) and the same edit list. Net Strict gains move from $+3.24$ to $+3.27$ pp on Eval and $+4.87$ to $+2.17$ pp on Transfer (paired shifts $+0.04\,[-1.69, 1.74]$ and $-2.70\,[-6.13, 0.68]$ pp). Both Eval gains survive Holm correction (none after removing diagnostic tasks), and Transfer survives only at 32 calls; neither establishes a step-budget effect (Appendix~\ref{app:width}).

\section{Limitations and Conclusion}
We study short Python functions on frozen checkpoints with differing prompts and failure distributions, plus a separate within-checkpoint RemeDi audit under its native prompts and block budgets (Appendix~\ref{app:remask}). Even 64 steps fall short of initial schedules; calls omit length and runtime, and intervals condition on sampled streams.

Blocking a copy repairs code when a useful alternative wins at commitment and survives later writes. Choosing positions first gives exact thresholds and tight bounds; coupling priority admits more histories. The largest Strict gains depend on knowing a repairable site. For blind repair, compare reachable Strict recoveries against retry cost; if coverage falls short, no reordering can close the gap.

\clearpage
\section*{Impact Statement}
Automatic repair can replace a correct answer or accept code that passes weak tests but fails in use. Evaluation should track both repairs and newly introduced errors. Executing generated code also requires isolation. Deployment calls for independent tests and human review of consequential changes.

\bibliographystyle{icml2027}
{\small\raggedright\setlength{\bibsep}{3pt}\bibliography{references}}

\onecolumn
\appendix\raggedbottom

\section*{Guide to the Appendix}
Appendix~\ref{app:protocol} defines the samples and tests. Appendices~\ref{app:pair} and~\ref{app:cube} develop the context diagnostics. Appendix~\ref{app:dose} proves the trajectory bounds. Appendix~\ref{app:action} explains why fitting a visibility model can mislead on a new mask. Appendix~\ref{app:blindprotocol} connects margins to execution. Appendices~\ref{app:feedback} and~\ref{app:remask} compare public feedback, remasking and learned revision. Appendix~\ref{app:coupled} tests the priority assumption. Appendix~\ref{app:controls} analyzes candidate lists, routing, retry budgets and resource limits.

\section{Samples and Context Probes}\label{app:protocol}
\paragraph{Notation.}
\begin{center}
\begin{tabular}{@{}llll@{}}\toprule
$\mathcal S$ & changed sites & $S(i,v)$ & stability of replacement $v$\\
$\mu$ & mixture of mask laws & $M$ & copy margin at commitment\\
$D$ & initial gap to the patch & $U$ & ban minus free outcome\\
$a$ & parity coefficient & $C,t$ & natural copy indicator and write round\\
\bottomrule\end{tabular}
\end{center}

\paragraph{Unit of analysis.}
A draft is a model--problem pair. The same task can yield a passing draft for one checkpoint and a failure for another. All masks and noise draws on such drafts remain in the same problem cluster. The diagnostic samples span development and evaluation problems. We remove all models' drafts of a problem when excluding it. Eval and Transfer share tasks, so a difference in their means cannot identify an effect of pretraining.

\paragraph{How sites are obtained.}
Syn-Dev starts with passing MBPP development programs admitting a failing single-token corruption. Real-Dev starts with generated failures. The development search tries up to 64 length-preserving lexical substitutions per failure. Lex-89 uses MBPP validation and test and HumanEval, with up to 256 single substitutions proposed by reference alignment, operator or constant changes and variable replacements. We require an exact tokenizer round trip, unchanged response length, and one to eight changed positions. The original must fail and the patch pass under five hash seeds. A successful substitution identifies a witness relative to the public tests~\citep{smith2015overfit}. Reference programs enter this diagnostic search only.

\paragraph{Measuring context.}
For each Lex-89 draft we keep the prompt, non-code response and token count fixed. Each interior level in Table~\ref{tab:context} uses eight independent permutations, with nested subsets within a permutation. We round the number of visible tokens to the nearest integer. The two endpoints are deterministic. For the shuffled control we permute visible token values across their positions eight times and average within draft. We use untempered logits at the target position for LLaDA and one position earlier for Dream. Means give equal weight to drafts within a model. Diag-84 restricts the design to single-token edits.

\begin{table}[H]
\centering\caption{Lex-89. Positive counts refer to the full minus empty gap. Mean gaps in nats at each visibility level and simultaneous bounds for the matched contrast across the grid family.}\label{tab:context}
\small\setlength{\tabcolsep}{5pt}
\begin{tabular}{@{}lrrrrrrrrr@{}}\toprule
Model & Drafts & Positive & 0\% & 10\% & 25\% & 50\% & 75\% & 100\% & $\Delta_f$ interval\\
\midrule
LLaDA & 39 & 36 & 4.02 & 7.72 & 8.92 & 9.79 & 10.49 & 11.01 & $[1.18, 2.85]$\\
Dream & 50 & 44 & 2.15 & 4.46 & 6.34 & 7.44 & 7.97 & 8.37 & $[0.25, 1.39]$\\
\bottomrule\end{tabular}
\end{table}

\paragraph{Sampling uncertainty.}
For the gap contrasts we resample problems within model and recompute the mean from the draft contrasts. The four-count grid was examined alongside other choices. To address selection, we take the maximum absolute standardized deviation over all four-level subsets of the six visibility levels within each bootstrap sample. The 97.5th percentile within each model targets joint 95\% coverage across the two models by a union bound, subject to bootstrap accuracy.

\paragraph{Initial failures and coverage.}
Table~\ref{tab:cconfig} describes Holdout generation before any retry. EvalPlus covers 190/513 MBPP drafts and 165/165 HumanEval drafts. Coverage counts model--problem pairs, including both models when both fail.

\begin{table}[H]
\centering\caption{Initial generation and augmented coverage among public failures. A dash means the shard metadata omit block length.}\label{tab:cconfig}
\footnotesize\setlength{\tabcolsep}{6pt}
\begin{tabular}{@{}llrrrrrr@{}}\toprule
Benchmark & Model & Length & Block & Steps & Temp. & Seed & Covered/failed\\
\midrule
MBPP & LLaDA & 256 & 32 & 256 & 0 & 20261130 & 118/303\\
MBPP & Dream & 256 & 32 & 512 & 0.1 & 20261130 & 72/210\\
HumanEval & LLaDA & 512 & -- & 512 & 0 & 20261124 & 93/93\\
HumanEval & Dream & 512 & -- & 512 & 0.1 & 20261124 & 72/72\\
\bottomrule\end{tabular}
\end{table}

\paragraph{Execution and data versions.}
We run programs in bubblewrap with CPU, alarm and parent limits of 6/7/9 seconds for primary scoring and 30/32/35 for resource review. The snapshots below are the Hugging Face datasets identified by repository and exact Git revision. The SHA-256 of each Parquet file matches the upstream large-file object. The last two hashes identify our Python test builder and execution wrapper. We use the tests embedded in these snapshots directly, without a separate EvalPlus package.

\begin{flushleft}\footnotesize\ttfamily 
evalplus/mbppplus\quad 8a14ef6256e2d9ba80a03e9ce57ee349a69e6399\\
evalplus/humanevalplus\quad 084b2ab17b4c045817861dd12e8d2fc7cb6c4f85\end{flushleft}
\begin{flushleft}\footnotesize\ttfamily mbppplus.parquet\quad dc20030b3788fccf617444edcb34138ef13d7e4fafd17bfcb8c1279dbb12399b\\
humanevalplus.parquet\quad 4436f5c03d77c17e0cbc57543b90665b5c1266f55a43992a5ed7922cd34a7558\\
evalplus.py\quad c98d8a09449ed83980b5305a58ff97ebea5bcfb7bda43780a3118aa2afb8bf0d\\
grade.py\quad aa62a90208959711c2ee0012ce561ba92b759a9e473551f96f4dbff7d7b8ada0\\\end{flushleft}
For MBPP+, select the integer task identifier. Strip trailing whitespace from the program, append the lines in \texttt{test\_imports} in order, then the supplied \texttt{test} field. For HumanEval+, select the HumanEval task identifier and append the supplied \texttt{test} and a call to \texttt{check} with the named entry point. Separate fields with newlines and include a final newline. Public stopping uses the original benchmark assertions. Apply the augmented tests to the same program, without feeding any result back to search. Resource failures count as failures unless explicitly reporting the longer limits. The supplement provides paired decisions and costs, a CPU analysis script and a checker for the exact test strings assembled from both snapshots.

\section{Testing interactions by matching mask distributions}\label{app:pair}

We apply polynomial symmetrization \citep{bunthaler} and the duality between moment matching and approximation \citep{wuyang}. Our use of these tools differs from assigning credit to particular feature subsets \citep{shapleytaylor,jumelet}. We ask which response models can explain an execution-tested edit's preference curve. The target is a fixed forward pass with the prompt, edit sites, other non-code tokens and length held fixed.

\paragraph{Theorem 1 (pairwise approximation).}
Let $f(x)$ be the initial gap on visibility mask $x$. For two laws $A,B$ matching all singleton and pair inclusion probabilities, write $\Delta_f=\mathbb E_A f-\mathbb E_B f$ and $\mu=(A+B)/2$. Every draft-specific quadratic $q$ in $x$ satisfies
\begin{equation}\label{eq:pairbound}
 \mathbb E_\mu |f-q|\ge|\Delta_f|/2 .
\end{equation}
Indeed, moment matching gives $\Delta_q=0$. Apply the triangle inequality to $\Delta_{f-q}$. The construction below attains the bound for approximation of count means.

\subsection{Construction and sharpness}

Let $U_k$ denote the uniform law on binary vectors of weight $k$. For any function $f$ define $\overline f_k=\mathbb E_{U_k} f$. For $d+2$ distinct counts $k_0<\cdots<k_{d+1}$, let
\[
 b_i=\left[\prod_{j\ne i}(k_i-k_j)\right]^{-1},\qquad
 w_i=\frac{\mathrm{sign}(b_1)b_i}{\sum_{j:b_j b_1>0}|b_j|}.
\]
Take $A=\sum_i(w_i)_+ U_{k_i}$ and $B=\sum_i(-w_i)_+ U_{k_i}$, where $u_+=\max(u,0)$. For any polynomial $p$ of degree at most $d$, the coefficient of degree $d+1$ in its Lagrange interpolant is $\sum_i b_i p(k_i)=0$. Taking $p=1$ verifies that both laws have mass one. For a subset $T$ of $s\le d$ positions,
\[
 \mathbb E_{U_k}\prod_{j\in T} x_j=\binom{k}{s}\Big/\binom{n}{s}.
\]
This polynomial in $k$ has degree $s$. Hence the two laws match all inclusion probabilities through order $d$, even for nonexchangeable coefficients in the response. For the unrounded grid $(0,.1,.5,1)n$ the signed weights are $(-18,25,-9,2)/27$. Actual computations use $k_i=\mathrm{round}(nr_i)$ with ties to even and $n=|\mathcal C\setminus\mathcal S|$ for each draft. All counts in each design are distinct.

\paragraph{Exact approximation of count means.}
Write $m_i=\overline f_{k_i}$ and $\Delta=w^\top m$. A degree-$d$ response in the visibility indicators has means $p(k_i)$ for some polynomial of degree at most $d$. Conversely every such polynomial can be realized by expanding $p(\sum_j x_j)$ and using $x_j^2=x_j$. The column space of polynomial evaluations has dimension $d+1$ and equals $w^\perp$. Therefore
\[
 \min_{\deg p\le d}\ \max_i |m_i-p(k_i)|=|\Delta|/2.
\]
The lower bound follows from $\|w\|_1=2$. For equality take $p(k_i)=m_i-\mathrm{sign}(w_i)\Delta/2$, which belongs to $w^\perp$. For a function constant within each count, this construction also attains Eq.~\eqref{eq:pairbound} for $d=2$. For an arbitrary function, within-count variation can make the absolute error larger. The signed population mean $\mathbb E_{\rm draft}\Delta/2$ lower-bounds the average error even when each draft gets its own best coefficients. Taking absolute values of noisy draft estimates before averaging could inflate this quantity.

\paragraph{What can be inferred about positions?}
The test can detect dependence beyond pairs without identifying its location. For instance $f(x)=(\sum_j x_j)^3$ has a nonzero contrast even though the count suffices. Conversely $x_1x_2x_3-x_1x_2x_4$ has zero mean at every count. A null result cannot establish pairwise structure. Neither an attention mechanism nor a specific number of causal tokens follows from the test.

\paragraph{Evidence from the lexical sample.}
Using four visibility counts, $\Delta_f$ averages $2.02\;[1.47, 2.61]$ nats for LLaDA and $0.82\;[0.45, 1.23]$ for Dream (pointwise 95\% intervals). Both contrasts survive simultaneous adjustment over 30 model--grid comparisons as described in Appendix~\ref{app:protocol}. Since $A$ and $B$ mix different counts, even a response depending only on the count can produce this difference.

\section{A fixed-count test with exact pair balance}\label{app:cube}

A response that depends only on the visible count could explain a difference between two mixtures of counts. To remove this ambiguity we fix $k=\mathrm{round}(n/4)$ separately for every draft. We ask how well any quadratic in visibility can fit the gap when its coefficients may depend on $k$.

\paragraph{Construction.}
Permute the $n$ positions uniformly. Split the first $k$ into three nonempty blocks by taking every third entry, then split the next $k$ identically. These form three matched pairs of blocks. Choose one block from each pair according to $b\in\{0,1\}^3$. Write $x_b$ for the resulting visibility vector and $\chi_b=(-1)^{b_1+b_2+b_3}$. The four even and four odd choices show every position and every pair equally often across the two sides. Indeed, any such inclusion event depends on at most two bits. Flipping the remaining bit reverses parity and preserves that event. This balance holds for each realized group of eight masks, without averaging over permutations.

\paragraph{Proposition~\ref{prop:balance} (fixed count).}
For one group $G$ define $\beta_G(f)=\tfrac18\sum_b\chi_b f(x_b)$. For every $1\le p\le\infty$ the minimum $L_p$ error under the uniform law on $G$, over all pairwise models $q$, is $|\beta_G(f)|$.

\paragraph{Proof of Proposition~\ref{prop:balance} (exact error on eight masks).}
On these eight inputs, each visibility indicator is zero, a bit, or its complement. Conversely a representative position from each second block recovers the corresponding bit. The restricted quadratic space therefore has dimension seven, spanned by the constant, three bits and their three pair products. Its orthogonal complement is spanned by $\chi$. Hence $f-\beta_G(f)\chi$ on the group has a quadratic representation. Its residual has constant magnitude $|\beta_G(f)|$. No fit can improve this value because $|\beta_G(f-q)|=|\beta_G(f)|\le \mathbb E_G |f-q|\le \|f-q\|_{L_p(G)}$.

\paragraph{A bound for ordinary uniform masking.}
Every vertex is marginally a uniform $k$-subset under the random permutation. For a common model on the whole slice, minimizing separately on each group can only decrease the error. Thus for $U_k$ uniform over all $k$-subsets,
\[
 \inf_q\mathbb E_{U_k}|f-q|\ \ge\ \mathbb E_G|\beta_G(f)|,\qquad
 \inf_q\mathbb E_{U_k}(f-q)^2\ \ge\ \mathbb E_G\beta_G(f)^2 .
\]
This explains why we average magnitudes. Interchanging two blocks in a pair changes the sign, leaving the approximation error invariant. The empirical average estimates the right side. It is not a deterministic lower confidence limit for all $k$-subsets.
\section{Theorem 2 and the order of selection}\label{app:dose}
Consider a deterministic decoder that commits positions irrevocably. It chooses the next positions from the unmodified model scores. At a designated position $i$ it then subtracts $\lambda\geq 0$ from the logit of the draft token $y_i$, only for deciding what to write. A tie preserves the unmodified winner when possible, and otherwise uses token index. All further decisions use the resulting tokens. The decoder does not carry the modified scores forward. These conditions distinguish the intervention from a penalty that also changes the position order.

\paragraph{Theorem 2 (sharp number of trajectories, restated).}
For one designated position, let $C$ indicate that the unmodified decoder would copy $y_i$ when it actually selects that position, and let $M$ be the logit of $y_i$ minus the largest competing logit at that instant. For any deterministic outcome $Y$ of the completed program, including a test indicator,
\begin{equation}\label{eq:dose}
 Y_\lambda=Y_0+\mathbf{1}\{C=1,M<\lambda\}(Y_\infty-Y_0),
\end{equation}
where $\infty$ forbids the original at commitment. For $k$ designated positions and a common $\lambda$, there are at most $2^k$ distinct trajectories. If each round $j$ commits a fixed number $k_j$ of designated positions along every path, the sharper bound is $\prod_j(1+k_j)$. Both bounds are attainable. In particular, parallel commitment in one round allows at most $k+1$ trajectories, while sequential commitment can attain $2^k$.

\emph{Proof.}
All trajectories with a common history see the same scores and choose the same next positions. At any designated position, a non-original winner stays the winner. If the original is best, the strongest alternative replaces it precisely above the threshold $M$. For a single position this fixes the remaining trajectory and gives Eq.~\eqref{eq:dose}. For multiple positions, the set of penalties consistent with the history is an interval. Within it, committing $d$ designated positions at once introduces at most $d$ cuts and thus at most $d+1$ subintervals. Other positions introduce none. Multiplication proves the bound for a fixed schedule. With $r$ designated positions left, induction bounds the leaf count after $d>0$ commitments by $(d+1)2^{r-d}\leq 2^r$, even when the schedule depends on the history.

For sharpness restrict $\lambda$ to $(0,1]$. At every reachable history, partition its interval into $d+1$ equal pieces. Give the next $d$ positions binary logits with original-token margins equal to the $d$ interior cuts. Each activates a different threshold and has confidence above $1/2$. All other open positions have two equal logits. Confidence priority therefore admits exactly the required group. Every subinterval writes a distinct vector, retained in the final output. Applying this construction recursively attains the product. Taking one position per round gives the exponential bound. \hfill$\square$
\subsection{Single-target coupled priority}\label{app:tight}
\paragraph{Proof of Proposition~\ref{prop:coupled}.}
Fix the input and deterministic tie rules. A history is the ordered sequence of rounds, each recorded as a set of position--token pairs. The quotas $q_1,\ldots,q_T$ are fixed and sum to the number of open positions. Conditional on the same history, all positions except the target have a common priority order and fixed write tokens across penalties. The target's unpenalized logits are also fixed given that history. Only its priority and its greedy write may use the penalty. A round first takes the top $q_j$ positions, then writes simultaneously. Apart from the round index and fixed input, only committed tokens and their locations persist.

For each $j$, restrict attention to penalties for which the target is still open just before round $j$. Their histories coincide. This holds initially. If the target stays out of round $j$, the first $q_j$ other positions in the common order must be written, with their common tokens. Induction proves the claim without any connectedness assumption on the set of penalties. For a first selection in round $t$, necessarily $q_t>0$, the other selected positions are exactly the first $q_t-1$ in that order. Their tokens are fixed. Subtracting $\lambda$ from the original logit leaves the order of the alternatives unchanged, so the target writes either the original or the fixed best alternative. Once written, it leaves no penalized state. Each of those two choices fixes the entire suffix by determinism. Every penalty has a first selection because the quotas exhaust the open positions. Summing over the possible rounds gives at most $2T$ histories. This argument would fail if unselected positions retained altered scores or if the penalty reordered other positions directly.

\paragraph{Attaining every round twice.}
Use $T$ sites with one write per round. Keep logits independent of history. Give the target binary logits $(M-\lambda,0)$ and the other sites $(h_j,0)$ with $M>h_1>\cdots>h_{T-1}>0$. Priority is the highest softmax probability, with a fixed position tie rule. The target has priority $\sigma(|M-\lambda|)$, where $\sigma$ is the logistic function. Write $h_0=M$ and $h_T=0$. For any $t$ choose $z\in(h_t,h_{t-1})$. At both $\lambda=M-z$ and $\lambda=M+z$ exactly $t-1$ sites outrank the target. It writes the original on the first branch and the alternative on the second. Distinct rounds change the position history and distinct branches change the written token. Thus all $2T$ histories occur even away from ties. In this example the other tokens are fixed, so the final token sequence takes only two values. Extraction and testing can merge outputs further. \hfill$\square$

\paragraph{Finite check.}
For $T=2,\ldots,8$ set $M=T$ and $h_j=T-j$. Compare absolute binary logit gaps exactly. Partition the half-line at zero, $M$, and every $M\pm h_j$. Evaluate each boundary, each bounded interval midpoint and a point beyond the largest boundary. Both priority order and token identity are constant inside each cell. The enumerated history counts are 4, 6, 8, 10, 12, 14, 16. Appendix~\ref{app:coupled} compares these capacity bounds with observed histories on a sparse grid.

\section{Theorem 3 and prediction at an unseen mask}\label{app:action}
Theorem~1 and Appendix~\ref{app:cube} concern the initial preference gap. We now apply the same visibility design to the value of an actual intervention. The analysis uses the classical threshold-degree obstruction for parity~\citep{odonnell2008threshold} and the idea of deleted prediction residuals~\citep{allen1974prediction}. We derive the exact action loss and determine which beneficial interventions an interpolating rule misses on a held-out mask.

\paragraph{Eight masks and binary execution.}\label{sec:action}
For the experiment, take $m=3$, $Y_0(b),Y_\infty(b)\in\{0,1\}$ and zero intervention cost $\tau=0$. Put $U_b=Y_\infty(b)-Y_0(b)$ and $a=\sum_b\chi_b U_b/8$. Theorem~3 gives the minimum mean absolute error $|a|$ for a quadratic. A score that chooses the ban only when positive can attain the best action at every mask unless $U=\chi$ or $U=-\chi$. In either exception the minimum mean loss is $1/8$. Fitting the other seven gains exactly gives the unique prediction $\widehat U_b^{(-b)}=U_b-8\chi_b a$. Every omitted mask has absolute prediction error $8|a|$.

\paragraph{Setting.}
Take $m$ disjoint pairs of nonempty blocks. Display one block per pair, indexed by $b\in\{0,1\}^m$. Set $N=2^m$ and $\chi_b=(-1)^{\sum_j b_j}$. For a fixed draft, write $Y_b^0=Y_0(b),Y_b^1=Y_\infty(b)$ for the outcomes with natural commitment and a ban respectively. Put $U_b=Y_b^1-Y_b^0$ and $a=N^{-1}\sum_b\chi_b U_b$. An intervention cost $\tau$ gives net values $V_b=U_b-\tau$. A score $q$ chooses the ban if $q_b>0$. Its regret compared with knowing the better action on every mask is
\[
 R(q)=N^{-1}\sum_b \left[\max(V_b,0)-\mathbf{1}\{q_b>0\}V_b\right].
\]
The two actions coincide when there is no natural copy. We charge $\tau$ for choosing the intervention whether or not it changes the program.

\paragraph{Theorem 3 (what a low-order visibility model can decide).}
Let $\mathcal Q$ be all real polynomials of degree at most $m-1$ in the individual visibility indicators, including a constant. For $m=3$ these are precisely models allowing arbitrary pairwise effects. Then
\begin{align}
 \min_{q\in\mathcal Q}N^{-1}\sum_b|U_b-q_b|&=|a|,\qquad
 \min_{q\in\mathcal Q}N^{-1}\sum_b(U_b-q_b)^2=a^2,\label{eq:cubevalue}\\
 \min_{q\in\mathcal Q}R(q)&=
 \begin{cases}
 N^{-1}\min_b|V_b| & \text{if all $\chi_b V_b$ are strictly positive or all strictly negative},\\
 0 & \text{otherwise.}
 \end{cases}\label{eq:cuberegret}
\end{align}
If $q^{(-b)}$ interpolates $U$ on every corner except $b$, its value at $b$ is unique and equals
\begin{equation}\label{eq:cubeholdout}
 q_b^{(-b)}=-\chi_b\sum_{d\ne b}\chi_d U_d=U_b-N\chi_b a .
\end{equation}
Thus the absolute error at \emph{each} held-out corner equals $N$ times the best in-sample mean absolute error.

\emph{Proof.}
Each visibility indicator restricts to a bit, its complement or a constant. Conversely each bit is represented by the visibility of one token. All square-free monomials except the full product belong to the restriction. They are linearly independent on the Boolean cube, as seen by evaluating them on subsets in order of increasing size. They are orthogonal to $\chi$ by flipping an omitted bit. The restriction is therefore exactly the hyperplane $\chi^\perp$. The gap to the orthogonal projection $U-a\chi$ is $a\chi$. For any other fit the triangle inequality gives $\sum_b|U_b-q_b|\geq|\sum_b\chi_b(U_b-q_b)|=N|a|$. This proves both optimal values. Dropping one equation leaves a single missing value fixed by orthogonality, giving Eq.~\eqref{eq:cubeholdout}.

For the decision, any scores on this finite set can have threshold ties removed by a sufficiently small negative shift without changing which scores are positive. Of all strict sign patterns, only $\chi$ and $-\chi$ cannot be realized in the hyperplane. Indeed, for any other sign pattern $s$, the entries of $\chi s$ have both signs. Choose positive magnitudes for $s$ so that the two sums of magnitudes agree. This gives scores orthogonal to $\chi$. If an ideal sign is unspecified at zero value, choose it to avoid the two excluded patterns. If the ideal signs are excluded and every value is nonzero, at least one error is necessary. Flipping one least costly sign suffices, proving Eq.~\eqref{eq:cuberegret} for $m\geq2$. For $m=1$ the same conclusion follows from comparing the two constant decisions. \hfill$\square$

\paragraph{Consequence for binary tests.}
Take $\tau=0$, so $U_b\in\{-1,0,1\}$. If $|a|<1$, even the least-squares fit $U-a\chi$ has the correct sign on every nonzero value. This does not imply good prediction. Suppose the ban never harms and yields $g_e$ gains on even masks and $g_o$ on odd masks. If $g_e\ne g_o$, the held-out rule $q_b^{(-b)}>0$ misses \emph{every gain on the more frequent side}. Its loss is $\max(g_e,g_o)/N$, at least half the available gain. Indeed, $Na=g_e-g_o$ is a nonzero integer. On a beneficial corner of the more frequent parity, Eq.~\eqref{eq:cubeholdout} gives $1-|g_e-g_o|\le0$. On a beneficial corner of the other parity it gives $1+|g_e-g_o|>0$. With equal counts interpolation is exact. This result is specific to interpolation of the rewards. It is not a lower bound for all learning rules.

\paragraph{Why measure the two functions separately?}
A high-order term in the original-to-patch gap need not change any winning token. Increasing an already dominant third logit can eliminate all copy switches for any such gap. Conversely an additive margin followed by a threshold can have nonzero parity contrast. For example, $\mathbf{1}\{b_1+b_2+b_3>2\}$ has absolute coefficient $1/8$ on the three-bit cube. Nonzero contrast of the repair outcome alone does not establish a high-order interaction in the underlying logits.
\paragraph{Verifying attainable decisions.}
Let $X$ contain a row per mask with the intercept, all visibility indicators and their pair products. To check simultaneous attainability we represent a score vector as $XX^\top w$. We find a vector $w$ by linear programming with unit margin on each nonzero net value, allowing a least-cost sign reversal in each group requiring one. We round a scaled solution to integers and check the regret by exact integer arithmetic. A feasible witness proves the lower bound is attained even with one set of coefficients per draft. Coefficients and decisions in this calculation use outcomes. They describe the function class, without providing an implementable policy.
\paragraph{Ridge path on the swap design.}
Use the $N-1$ non-parity Walsh features on the $m$-bit cube,
$\phi_I(b)=N^{-1/2}(-1)^{\sum_{j\in I} b_j}$ for $I\subsetneq\{1,\ldots,m\}$.
Their columns have unit norm on the complete design. Fit all but corner $b$ by minimizing the sum of squared residuals plus $\eta\ge0$ times the squared coefficient norm, either including or excluding the intercept. Define
\[
  H_b=-\chi_b\sum_{d\ne b}\chi_d U_d,\qquad T_b=\sum_{d\ne b} U_d.
\]
Here $H_b$ is the prediction in Eq.~\eqref{eq:cubeholdout}. The shrinkage parameter $\eta$ controls a statistical fit and is distinct from the copy penalty $\lambda$ used in decoding.

\paragraph{Corollary to Theorem 3 (exact regularization path).}
The omitted predictions for the two choices are
\begin{equation}\label{eq:ridge}
 q_b^{\rm all}(\eta)=\frac{H_b}{1+N\eta},
 \qquad
 q_b^{\rm free}(\eta)=\frac{H_b+\eta T_b}{1+(N-1)\eta}.
\end{equation}
Penalizing the intercept preserves every zero-threshold decision at any finite penalty. Leaving it free gives a convex combination of interpolation and the mean of the other $N-1$ gains. These statements depend on the specified penalty in the orthonormal block coordinates. A coefficient norm over all individual token features would in general give a different fit.

\emph{Proof.}
Write $q$ for all $N$ fitted values, constrained by $\chi^\top q=0$. Orthonormality turns the penalty into $\eta\sum_d(q_d-\xi)^2$ with $\xi=0$ or $\xi=\bar q$ respectively. The observed rows determine every fitted value, so the optimum is unique. For a common multiplier $\gamma$, the first-order conditions are
\[
  \mathbf 1\{d\ne b\}(q_d-U_d)+\eta(q_d-\xi)+\gamma\chi_d=0.
\]
Multiplying by $\chi_d$ and summing gives $N\gamma\chi_b=q_b-H_b$. Apply the equation at $b$. For $\xi=0$ this proves the first prediction. For a free intercept summation without the factor $\chi_d$ gives $N\bar q=q_b+T_b$. Substitution proves the second. \hfill$\square$

\begin{figure*}[t]
\centering\includegraphics[width=.96\textwidth]{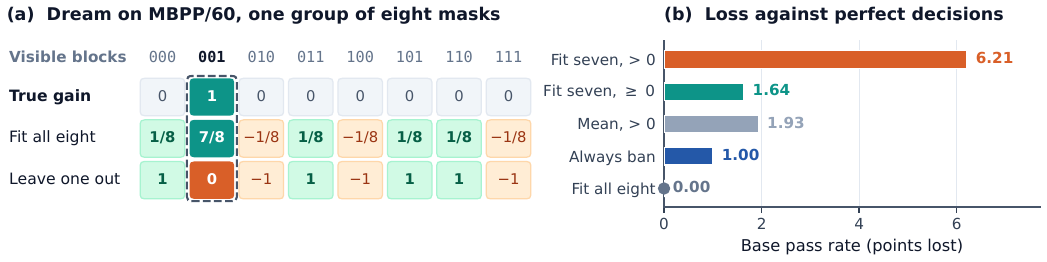}
\caption{\textbf{Prediction on an unseen Diag-84 mask.} (a) Omitting the highlighted gain leaves seven zeros. The bottom row, Leave one out, combines eight different fits evaluated only at their respective omitted masks. (b) Mean Base loss across 336 groups. Fitting all eight uses the answer to the held-out decision. The first three rules use only the other seven outcomes.}\label{fig:action}
\end{figure*}

\paragraph{Empirical check.}
We execute both actions at every corner, without selecting by $D$. On 2,688 trials the ban changes Base success from 6.77\% to 41.89\%. The best fit has nonzero error in 76/336 groups. Mean absolute error is 3.27 pp in sample and 26.19 pp at the omitted corner. With all labels, the integer feasibility check attains zero Base decision regret on every diagnostic draft. On the covered subset, always banning moves Strict from 7.85\% to 23.88\%, a paired change of $+16.03\;[6.83, 27.31]$ pp.

\paragraph{Why the decision rule matters.}
Fitting seven masks misses 165/971 gains. When all seven labels are zero, they cannot distinguish a sole benefit from a sole harm at the remaining corner (Fig.~\ref{fig:action}). Banning on a tie instead of leaving the natural write narrows the gap to always banning from $-5.21$ to $-0.63$ Base pp and $-2.16$ to $+0.00$ Strict pp. These are diagnostics of interpolation on a fixed design. Neither the fitted scores nor the regularization path below are inputs to the repair policy.

\begin{table}[H]
\centering\caption{Diag-84. Leave one mask out. Ridge leaves the intercept free. A $\geq$ includes zero predictions in the ban region. Misses and harms count forgone gains and induced losses against perfect decisions. Intervals cluster by task.}\label{tab:ridge}
\small\setlength{\tabcolsep}{5pt}
\begin{tabular}{@{}llrrrrr@{}}\toprule
Test & Rule & Pass & Rate (\%) & Miss & Harm & vs.\ ban (pp, 95\% CI)\\
\midrule
Base & Free & 182/2688 & 6.77 & 971 & 0 & --\\
Base & Ban & 1126/2688 & 41.89 & 0 & 27 & --\\
Base & Interpolation & 986/2688 & 36.68 & 165 & 2 & $-5.21\;[-7.35, -3.16]$\\
Base & Interpolation $\geq$  & 1109/2688 & 41.26 & 34 & 10 & $-0.63\;[-1.71, 0.43]$\\
Base & $\eta=1/7$ & 1087/2688 & 40.44 & 61 & 5 & $-1.45\;[-2.64, -0.27]$\\
Base & $\eta=1$ & 1105/2688 & 41.11 & 43 & 5 & $-0.78\;[-1.51, 0.00]$\\
Base & $\eta=2$ & 1106/2688 & 41.15 & 35 & 12 & $-0.74\;[-1.35, -0.07]$\\
Base & $\eta=2$, $\geq$ & 1130/2688 & 42.04 & 9 & 14 & $+0.15\;[-0.22, 0.68]$\\
Base & Neighbor mean & 1101/2688 & 40.96 & 39 & 13 & $-0.93\;[-1.71, -0.15]$\\
Strict & Free & 98/1248 & 7.85 & 204 & 0 & --\\
Strict & Ban & 298/1248 & 23.88 & 0 & 4 & --\\
Strict & Interpolation & 271/1248 & 21.71 & 31 & 0 & $-2.16\;[-3.77, -0.74]$\\
Strict & Interpolation $\geq$  & 298/1248 & 23.88 & 3 & 1 & $+0.00\;[-0.72, 0.72]$\\
Strict & $\eta=1/7$ & 292/1248 & 23.40 & 10 & 0 & $-0.48\;[-1.36, 0.33]$\\
Strict & $\eta=1$ & 293/1248 & 23.48 & 9 & 0 & $-0.40\;[-0.80, 0.00]$\\
Strict & $\eta=2$ & 291/1248 & 23.32 & 9 & 2 & $-0.56\;[-0.96, -0.23]$\\
Strict & $\eta=2$, $\geq$ & 296/1248 & 23.72 & 3 & 3 & $-0.16\;[-0.51, 0.00]$\\
Strict & Neighbor mean & 291/1248 & 23.32 & 9 & 2 & $-0.56\;[-0.96, -0.23]$\\
\bottomrule\end{tabular}
\end{table}

\section{From Known Sites to Blind Decisions}\label{app:blindprotocol}

\paragraph{Timing and identity.}
Let $t$ denote the target commitment step of the unmodified decoder. Let $v_0$ and $v_t$ be its top predictions at initialization and immediately before commitment. Let $w_0,w_t$ denote the strongest alternatives to the original at the same two states. Record the predictions before intervening. In a late run we follow the unmodified decoder up to step $t$ and set the target there. In an early run we include it in round one, displacing the lowest-ranked selected position if necessary. Later rounds use the updated context and recompute priorities. Early versus late therefore includes the displacement and all subsequent responses.

For $b\in\{v,w\}$ write $F_b(t',s)$ for the executed pass indicator with timing $t'\in\{1,t\}$ and value $b_s$, $s\in\{0,t\}$. We execute all four combinations. The change $F_b(1,0)-F_b(t,t)$ sums the two terms
\[
 \tfrac12\sum_{s\in\{0,t\}}[F_b(1,s)-F_b(t,s)],
 \qquad
 \tfrac12\big[F_b(1,0)-F_b(1,t)+F_b(t,0)-F_b(t,t)\big].
\]
The first term moves the write at fixed token and the second changes the token at fixed timing. The direct ban instead writes $w_t$ at $t$. Single write evaluates that replacement in the original code. Full decoding completes all open positions.

\paragraph{Which masks enter the comparison?}
Within each swap group, the two extremes give one low--high pair. Both interventions apply to each extreme. Covered groups supply 312 Strict outcomes per arm. The full cube keeps all eight masks per group, including those extremes. These are overlapping summaries.

\paragraph{Classifying Strict gains.}
We require the designated patch token and the same extracted program hash for exact reproduction. For other single-site repairs the replacement token differs and a one-site insertion into the original draft witnesses the final program. For the cube the witness comes from an observed single write at the same site in the same draft. On fresh masks it comes from the same trial. The remaining wins differ from the original draft at multiple lexical units. The paired comparison instead compares free and blocked code. We use Python lexical edit distance greater than one on the cube, where complete final token IDs are unavailable. A lexical unit need not be a model token. Fresh masks retain paired ID counts. These definitions allow a common rewrite on both arms.

\paragraph{How many problems supply the gains?}
The 17 drafts with Strict-passing patches cover 16 problems. At least one gain occurs on 15 of them. Across all covered drafts the Strict change ranges from 13.82 to 16.89 pp when we remove each problem in turn. On fresh masks gains come from 7 problems. Among patches that pass only Base at the primary limit, 3 augmented checks end in forced termination. With extended limits 1 of these passes. The split in Table~\ref{tab:patch} always uses primary labels.

\paragraph{What can be observed?}
The initial patch gap $D$ needs a supplied patch. The initial margin $m_0$ compares the original with its strongest alternative. The two stored margins identify $1[h>0]=1[D>m_0]$ even when it lacks the full competitor count. Blind trials have no supplied patch. At commitment, $M$ and round $t$ are measured on the natural path, before applying a ban. They cannot guide an initial decision without that decode.

\paragraph{Cross-validation.}
We condition on natural copies and fit a multinomial logistic model to observed classes of $U\in\{-1,0,1\}$ with an $L_2$ penalty and inverse regularization strength one. We use five unshuffled group folds by problem, sharing the fold across models and masks and standardizing only on training data. The prior uses training class frequencies. Brier averages squared probability errors for a win over all held-out trials. AUROC compares wins with all other outcomes in the same fold, giving half credit for ties and weighting by comparable pair counts. Pooling predictions across folds can make even a constant prior look worse than chance because a fold rich in positives tends to leave fewer positives in training. The within-problem diagnostic compares raw $-M$ between wins and other outcomes within each mixed problem.

\begin{table}[H]
\centering\caption{Known-site natural copies on the covered cube. Each block repartitions the same trials. Hit measures whether the strongest alternative is the patch token. The last three columns partition Strict wins by extracted code. Quintiles use sample margins with tied observations kept together.}\label{tab:bins}
\small\setlength{\tabcolsep}{5pt}
\begin{tabular}{@{}llrrrrrrrr@{}}\toprule
Group & Range & $n$ & Tasks & W/L/T & Win \% & Hit \% & Exact & Other & Multi\\
\midrule
Fixed & $[0, 1)$ & 70 & 9 & 35/0/35 & 50.00 & 50.00 & 33 & 2 & 0\\
Fixed & $[1, 2)$ & 61 & 8 & 30/0/31 & 49.18 & 83.61 & 27 & 0 & 3\\
Fixed & $[2, 4)$ & 199 & 16 & 64/0/135 & 32.16 & 71.36 & 36 & 2 & 26\\
Fixed & $[4, 8)$ & 445 & 26 & 58/4/383 & 13.03 & 48.09 & 31 & 22 & 5\\
Fixed & $[8, \infty)$ & 287 & 15 & 17/0/270 & 5.92 & 35.89 & 7 & 2 & 8\\
\midrule
Quintile & $[0, 2.875)$ & 199 & 17 & 91/0/108 & 45.73 & 69.35 & 75 & 2 & 14\\
Quintile & $[2.875, 5.15)$ & 226 & 21 & 54/0/172 & 23.89 & 48.67 & 23 & 15 & 16\\
Quintile & $[5.15, 6.8125)$ & 209 & 22 & 39/3/167 & 18.66 & 54.07 & 27 & 8 & 4\\
Quintile & $[6.8125, 8.625)$ & 214 & 19 & 4/1/209 & 1.87 & 58.88 & 2 & 2 & 0\\
Quintile & $[8.625, \infty)$ & 214 & 12 & 16/0/198 & 7.48 & 27.10 & 7 & 1 & 8\\
\midrule
Round & $1$ & 5 & 3 & 0/0/5 & 0.00 & 0.00 & 0 & 0 & 0\\
Round & $2$ & 20 & 7 & 0/0/20 & 0.00 & 15.00 & 0 & 0 & 0\\
Round & $3$ & 67 & 12 & 2/0/65 & 2.99 & 31.34 & 2 & 0 & 0\\
Round & $4$ & 111 & 19 & 4/0/107 & 3.60 & 38.74 & 1 & 1 & 2\\
Round & $5$ & 154 & 26 & 34/0/120 & 22.08 & 32.47 & 7 & 9 & 18\\
Round & $6$ & 209 & 26 & 29/0/180 & 13.88 & 44.50 & 8 & 7 & 14\\
Round & $7$ & 261 & 25 & 31/1/229 & 11.88 & 62.07 & 19 & 8 & 4\\
Round & $8$ & 235 & 22 & 104/3/128 & 44.26 & 73.62 & 97 & 3 & 4\\
\bottomrule\end{tabular}
\end{table}
\begin{table}[H]
\centering\caption{Held-out problems. AUC and Brier target a Strict win. MSE targets signed utility. Folds reports how many folds contain a comparable pair.}\label{tab:cv}
\small\setlength{\tabcolsep}{5pt}
\begin{tabular}{@{}llrrrrrr@{}}\toprule
Design & Inputs & $n$ & Wins & Folds & AUC & Brier & MSE\\
\midrule
Cube, known & Prior & 1062 & 204 & 5 & 0.500 & 0.1606 & 0.1665\\
Cube, known & $M$ & 1062 & 204 & 5 & 0.791 & 0.1423 & 0.1474\\
Cube, known & $t$ & 1062 & 204 & 5 & 0.713 & 0.1557 & 0.1633\\
Cube, known & $M,t$ & 1062 & 204 & 5 & 0.783 & 0.1458 & 0.1515\\
Cube, known & $D$ & 1062 & 204 & 5 & 0.754 & 0.1367 & 0.1408\\
Cube, known & $D,1[h>0]$ & 1062 & 204 & 5 & 0.719 & 0.1431 & 0.1471\\
Cube, known & $D,1[h>0],M,t$ & 1062 & 204 & 5 & 0.738 & 0.1486 & 0.1519\\
\midrule
Fresh, known & Prior & 99 & 16 & 4 & 0.500 & 0.1430 & 0.1430\\
Fresh, known & $M$ & 99 & 16 & 4 & 0.757 & 0.1251 & 0.1251\\
Fresh, known & $t$ & 99 & 16 & 4 & 0.707 & 0.1343 & 0.1343\\
Fresh, known & $M,t$ & 99 & 16 & 4 & 0.745 & 0.1266 & 0.1266\\
\midrule
Eval, stability & Prior & 872 & 15 & 3 & 0.500 & 0.0171 & 0.0183\\
Eval, stability & $M$ & 872 & 15 & 3 & 0.268 & 0.0173 & 0.0185\\
Eval, stability & $t$ & 872 & 15 & 3 & 0.329 & 0.0172 & 0.0184\\
Eval, stability & $M,t$ & 872 & 15 & 3 & 0.396 & 0.0174 & 0.0186\\
\midrule
Eval, uncertainty & Prior & 890 & 11 & 2 & 0.500 & 0.0123 & 0.0158\\
Eval, uncertainty & $M$ & 890 & 11 & 2 & 0.727 & 0.0124 & 0.0159\\
\midrule
Eval, random & Prior & 1039 & 1 & 1 & 0.500 & 0.0010 & 0.0077\\
Eval, random & $M$ & 1039 & 1 & 1 & 0.500 & 0.0010 & 0.0077\\
\bottomrule\end{tabular}
\end{table}
\paragraph{Dependence on the locator.}
In Table~\ref{tab:cv}, stability selects the first eligible proposal under $S$. Uncertainty ranks the same pool by increasing probability of the original token when a quarter of the draft is masked. Random samples a nonblank ordinary token uniformly. The three selectors yield Strict wins on 4, 3 and 1 problems, respectively. For uncertainty the margin reaches AUROC 0.727, yet its Brier score is slightly worse than the prior's. With so few winning problems, the choice of site can change the ranking result sharply. We cannot conclude that the margin is universally uninformative.
\paragraph{Independent masks and penalty checks.}
The fresh partition uses the given site, the top eligible two-view location, or a uniformly sampled nonblank ordinary token. The proposed token is discarded. Decoding chooses the alternative at commitment. A missing blind location reuses the unmodified random-site run on both sides. For the common-mask comparison we intersect mask identifiers before testing, require the same unmodified program, and compare the two interventions on that subset. For the penalty replay we compare extracted program hashes from a direct two-nat run with the threshold prediction in Eq.~\eqref{eq:dose}.

\begin{table}[H]
\centering\caption{Fresh partitions. Pass counts pool three masks per draft. Paired percentage-point differences use problem clusters. Each site has its own eligible masks.}\label{tab:fresh}
\small\setlength{\tabcolsep}{5pt}
\begin{tabular}{@{}lllrrrrr@{}}\toprule
Cohort & Test & Site & Drafts & Free & Ban & Change [95\% CI] & $p$\\
\midrule
Diag-84 & Base & Given & 84 & 18 & 104 & $+34.13\;[24.80, 43.33]$ & $1.521\times10^{-9}$\\
Diag-84 & Base & Blind & 84 & 19 & 49 & $+11.90\;[5.83, 18.88]$ & $0.0004883$\\
Diag-84 & Base & Random & 84 & 17 & 11 & $-2.38\;[-5.68, 0.40]$ & $0.2188$\\
Diag-84 & Strict & Given & 39 & 9 & 25 & $+13.68\;[4.76, 25.00]$ & $0.01562$\\
Diag-84 & Strict & Blind & 39 & 10 & 18 & $+6.84\;[0.00, 15.38]$ & $0.25$\\
Diag-84 & Strict & Random & 39 & 8 & 4 & $-3.42\;[-8.77, 0.90]$ & $0.375$\\
Eval-355 & Base & Blind & 355 & 17 & 39 & $+2.07\;[0.63, 3.89]$ & $0.01172$\\
Eval-355 & Base & Random & 355 & 15 & 10 & $-0.47\;[-1.26, 0.27]$ & $0.3408$\\
Eval-355 & Strict & Blind & 355 & 13 & 27 & $+1.31\;[0.09, 2.97]$ & $0.125$\\
Eval-355 & Strict & Random & 355 & 10 & 4 & $-0.56\;[-1.23, 0.00]$ & $0.1562$\\
\bottomrule\end{tabular}
\end{table}

\paragraph{Probing and editing.}
We retain the prompt and locate the code in the response using decoded token boundaries. If localization fails we use the entire response. We do not propose an edit if extraction no longer gives the original code. We partition the code positions uniformly by a random permutation and cyclic assignment to four nearly equal groups. We mask one group per forward call, retaining its complement. We independently repeat with two groups. Each position is masked exactly once per partition. Six calls thus give two views per position, retaining approximately three quarters and one half of the code. We use seeds $2612161300+100000k+u$ for $k$ groups and problem number $u$ (adding 10000 for HumanEval).
 
For each position we take the union of the eight strongest non-original alternatives from each view. We skip special tokens, whitespace, replacements that differ only by surrounding whitespace, the replacement character and inserted code fences. We rank position--token pairs by decreasing $S$, breaking ties by position and then token ID. We examine at most the first 96 pairs, reject unparsable, empty or structurally unchanged code, and deduplicate by extracted program text. We retain at most four programs. Parsing uses Python syntax trees without location attributes. For HumanEval we check syntax before sanitization as well. This screening does not execute programs. No learned localization or test result enters the ranking.

\paragraph{Stability on independent masks.}
We fix the top eligible proposal before generating any new view. For each of 16 fresh permutations, choose a two- or four-group partition with equal probability and mask the group containing the chosen position. A win requires a strictly positive margin after penalizing the original. These additional calls play no part in selecting programs and are excluded from the policy cost.

\paragraph{Retry and gate.}
Generation fills nearly equal numbers of positions per step, with extras first. We rank by the highest untempered token probability and sample tokens with independent Gumbel noise scaled by the temperature. The mask is ineligible. We truncate at the first end-of-sequence token. The two short retries each use 16 steps. For Multi-G26 and Multi-G32 we take draws $d,(d+1)\bmod 8,(d+2)\bmod 8$ in order and stop at the first public pass. These are distinct noise lanes within each window. Windows overlap, so all eight remain in the same problem cluster.

\paragraph{Two-site search.}
Starting at zero, cross each distinct nonnegative margin of an original winner in order. All sites tied at a cut switch together. Exclude unchanged, duplicate and invalid candidates. A sequential search instead reevaluates the second site under the first write. Each child inherits the intersection of its own interval and its parent's interval. In Fig.~\ref{fig:paths}b the initial copy preserves a second decision that a large first-site penalty precludes.

\paragraph{Transfer protocol.}
Dream-Coder uses the original HumanEval prompt and two solved training demonstrations for MBPP, followed by the target problem and its public tests. We draw one initial 192-position response with 64 steps at temperature 0.2 per problem. Transfer-259 comprises the public failures. Only the public suite can trigger local editing.

\paragraph{Accounting for missed edits.}
Let $H$ indicate the presence of a Strict pass in a fixed edit list. The most an editor could add to G26 even with Strict outcomes and no public gate is $(1-G)H$. The retry gate removes $(P-G)H$ and stopping at a public-only edit removes $(1-P)(H-J)$. The realized increment is $(1-P)J$. The ceiling in the main text retains the public retry gate.

\section{Public Execution Feedback}\label{app:feedback}
\subsection{Signal and blind localization}
We record the first failure of the original program using the first three public MBPP assertions or HumanEval's base check. Empty source retains its own gate. We retain at most 256 characters, preferring the function frame or a public assertion. A name error without either can reduce to the exception type. We count from the function definition and retain the absolute program line separately. After freezing the message, we compare that line with the line of the first differing character between the original and the verified patch. Only Diag-84 has a target for this check.

\begin{table}[H]
\centering\caption{Initial public failures. Function lines and exact line hits overlap the exception rows. A dash indicates missing ground truth.}\label{tab:errors}
\small\setlength{\tabcolsep}{5pt}
\begin{tabular}{@{}lrrr@{}}\toprule
Signal & Diag-84 & Eval-355 & Transfer-259\\
\midrule
Empty & 0 & 1 & 55\\
SyntaxError & 0 & 3 & 75\\
NameError & 1 & 13 & 42\\
TypeError & 0 & 37 & 14\\
IndexError & 4 & 10 & 3\\
ValueError & 3 & 18 & 4\\
ZeroDivisionError & 0 & 0 & 1\\
RuntimeError & 0 & 2 & 0\\
AssertionError & 76 & 265 & 64\\
Timeout & 0 & 2 & 0\\
Other & 0 & 4 & 1\\
Inside function & 7 & 71 & 101\\
On verified line & 3 & -- & --\\
\bottomrule\end{tabular}
\end{table}

The model receives the sentence \emph{Previous buggy attempt failed public tests with: [summary] Fix the bug.} For instruction models the text ends the user turn. For Dream-Coder the demonstrations are unchanged. The text precedes the final solution marker on MBPP and appears as an indented comment after the HumanEval prompt. No reference or augmented result enters the message.

A three-call probe scores each position once. A six-call probe takes the worse of the two margins. Line priority moves positions on the reported line or either adjacent line ahead of the others, preserving order within each group. Without a usable line the global order applies. Top-$k$ counts the verified site anywhere in the first $k$ distinct eligible programs. We execute the first proposal separately. The best setting and the assertion subset are descriptive. A change in the number of probes also changes the view distribution.

\begin{table}[H]
\centering\caption{Diag-84. Top-one hits overall and on assertion failures (Assert), top-four coverage, and first proposal passes. Gains/losses and paired top-one differences compare with blind selection.}\label{tab:ranking}
\small\setlength{\tabcolsep}{4pt}
\begin{tabular}{@{}lrrrrrrrr@{}}\toprule
Probe, calls & Top 1 & Assert & Top 4 & Base & Strict & +/-- & pp [95\% CI] & $p$\\
\midrule
Blind, six & 20 & 16 & 36 & 18 & 7/39 & 0/0 & -- & --\\
Feedback, three & 21 & 17 & 35 & 20 & 6/39 & 4/3 & $+1.19\;[-4.94, 7.23]$ & $1$\\
With line, three & 21 & 17 & 35 & 20 & 6/39 & 4/3 & $+1.19\;[-4.94, 7.23]$ & $1$\\
Feedback, six & 19 & 15 & 37 & 19 & 7/39 & 0/1 & $-1.19\;[-3.75, 0.00]$ & $1$\\
With line, six & 19 & 15 & 37 & 19 & 7/39 & 0/1 & $-1.19\;[-3.75, 0.00]$ & $1$\\
\bottomrule\end{tabular}
\end{table}

\subsection{Feedback on retries and local edits}
A suffix FB conditions the retry on the initial message. A prefix FB conditions the edit on that message and gives priority to the reported line and its neighbors. FB-P2 uses three probe groups and a joint mask. FB-S2 checks the first two distinct proposals directly. Empty extracted code retains the paired unconditioned retry even when response tokens are available. We pair eight draws per draft. Local search is deterministic given the draft and prompt.

\paragraph{Defining the two inputs.}
The primary condition preserves original response tokens, cropped to the code span when it can be located. We check the response digest, extracted program and edit crop against those used for P2 for all 259 Dream-Coder failures. For 252 we reproduced the initial response from the same seed. The comparison reconstructs the editable span from the extracted source. It retokenizes the code, requiring identical re-extraction. On HumanEval it also tries body suffixes after the prompt, a docstring or a line ending in a colon. It prefers a candidate matching the recorded crop length and otherwise takes the first valid one. It yields 192 usable sequences, of which 87 equal the original crop and 105 differ. It yields no sequence for 67 drafts (55 empty and 12 nonempty). The prompt, retry width and draw key stay fixed. Only the editable tokens change. With no sequence, a standalone remask fails without a call or check and a fallback retains the retry.

\begin{table}[H]
\centering\caption{Eight draws on original responses. Base and Strict count passing trials. Calls and checks are realized means, Max lists their observed maxima and the last column gives Strict rates after extended execution. FB on a retry modifies its prompt. FB on an edit also prioritizes the reported line.}\label{tab:controls}
\footnotesize\setlength{\tabcolsep}{4pt}
\begin{tabular}{@{}llrrrrrrrr@{}}\toprule
Sample & Policy & Trials & Base & Strict & Strict \% & Calls & Checks & Max & 30 s \%\\
\midrule
Eval-355 & G32 & 2840 & 312 & 246 & 8.66 & 32.00 & 1.00 & 32/1 & 8.70\\
Eval-355 & G26 & 2840 & 316 & 254 & 8.94 & 26.00 & 1.00 & 26/1 & 9.01\\
Eval-355 & P2 & 2840 & 440 & 332 & 11.69 & 29.54 & 2.55 & 30/3 & 11.76\\
Eval-355 & G32-FB & 2840 & 258 & 212 & 7.46 & 32.00 & 1.00 & 32/1 & 7.57\\
Eval-355 & G26 + FB-P2 & 2840 & 461 & 340 & 11.97 & 29.54 & 2.59 & 30/3 & 12.04\\
Eval-355 & G26-FB + FB-P2 & 2840 & 383 & 277 & 9.75 & 29.66 & 2.64 & 30/3 & 9.75\\
Eval-355 & G26 + FB-S2 & 2840 & 429 & 316 & 11.13 & 28.67 & 2.72 & 29/3 & 11.20\\
Eval-355 & Conf-Remask-32 & 2840 & 33 & 24 & 0.85 & 20.40 & 1.00 & 32/1 & 0.85\\
Eval-355 & Rand-Remask-50 & 2840 & 32 & 26 & 0.92 & 26.98 & 1.00 & 32/1 & 0.92\\
Eval-355 & Perturb-Fallback & 2840 & 324 & 262 & 9.23 & 29.55 & 1.89 & 30/2 & 9.30\\
Eval-355 & G26 + Conf-Q & 2840 & 346 & 268 & 9.44 & 29.55 & 2.77 & 30/3 & 9.51\\
Eval-355 & G26 + Conf-S & 2840 & 324 & 262 & 9.23 & 29.55 & 2.78 & 30/3 & 9.30\\
Eval-355 & G26-FB & 2840 & 236 & 181 & 6.37 & 26.00 & 1.00 & 26/1 & 6.37\\
\midrule
Transfer-259 & G32 & 2072 & 472 & 386 & 18.63 & 32.00 & 1.00 & 32/1 & 19.02\\
Transfer-259 & G26 & 2072 & 366 & 306 & 14.77 & 26.00 & 1.00 & 26/1 & 15.15\\
Transfer-259 & P2 & 2072 & 457 & 382 & 18.44 & 28.89 & 1.62 & 30/3 & 18.82\\
Transfer-259 & G32-FB & 2072 & 475 & 380 & 18.34 & 32.00 & 1.00 & 32/1 & 18.73\\
Transfer-259 & G26 + FB-P2 & 2072 & 449 & 374 & 18.05 & 28.88 & 1.62 & 30/3 & 18.44\\
Transfer-259 & G26-FB + FB-P2 & 2072 & 444 & 359 & 17.33 & 28.85 & 1.61 & 30/3 & 17.71\\
Transfer-259 & G26 + FB-S2 & 2072 & 465 & 382 & 18.44 & 28.47 & 1.75 & 29/3 & 18.82\\
Transfer-259 & Conf-Remask-32 & 2072 & 347 & 276 & 13.32 & 19.95 & 1.00 & 32/1 & 13.32\\
Transfer-259 & Rand-Remask-50 & 2072 & 196 & 164 & 7.92 & 25.57 & 1.00 & 32/1 & 7.92\\
Transfer-259 & Perturb-Fallback & 2072 & 390 & 329 & 15.88 & 29.29 & 1.82 & 30/2 & 16.26\\
Transfer-259 & G26 + Conf-Q & 2072 & 524 & 433 & 20.90 & 29.23 & 2.58 & 30/3 & 21.28\\
Transfer-259 & G26 + Conf-S & 2072 & 448 & 373 & 18.00 & 29.26 & 2.63 & 30/3 & 18.39\\
Transfer-259 & G26-FB & 2072 & 386 & 317 & 15.30 & 26.00 & 1.00 & 26/1 & 15.69\\
\bottomrule\end{tabular}
\end{table}
\begin{table}[H]
\centering\caption{Dream-Coder input ablation over eight paired draws. Source reconstructs editable tokens from extracted code. Raw crops the original response. Rates use Strict. Differences are Raw minus Source. A prompt-only retry has no crop dependence.}\label{tab:changes}
\small\setlength{\tabcolsep}{4pt}
\begin{tabular}{@{}lrrrrrr@{}}\toprule
Policy & Trials & Source \% & Raw \% & Draw W/L & Task W/L/T & pp [95\% CI]\\
\midrule
G32-FB & 2072 & 18.34 & 18.34 & 0/0 & 0/0/259 & $+0.00\,[0.00, 0.00]$\\
G26 + FB-P2 & 2072 & 18.73 & 18.05 & 8/22 & 1/3/255 & $-0.68\,[-2.22, 0.77]$\\
G26-FB + FB-P2 & 2072 & 17.71 & 17.33 & 8/16 & 1/2/256 & $-0.39\,[-1.93, 0.77]$\\
G26 + FB-S2 & 2072 & 18.34 & 18.44 & 8/6 & 1/1/257 & $+0.10\,[-0.87, 1.16]$\\
Conf-Remask-32 & 2072 & 9.60 & 13.32 & 81/4 & 11/1/247 & $+3.72\,[1.54, 6.13]$\\
Rand-Remask-50 & 2072 & 5.89 & 7.92 & 49/7 & 19/2/238 & $+2.03\,[1.06, 3.14]$\\
Perturb-Fallback & 2072 & 16.22 & 15.88 & 1/8 & 1/2/256 & $-0.34\,[-0.97, 0.10]$\\
\bottomrule\end{tabular}
\end{table}

Conditioning both retry and fallback versus a full message-conditioned retry changes Strict by $+2.29\,[0.00, 4.73]$ pp on Eval and $-1.01\,[-3.67, 1.59]$ pp on Transfer. Adding an edit stage after an identical retry answers a separate question, since it can only add successes. Table~\ref{tab:fnest} gives those increments without a two-sided test.

\subsection{Paired comparisons and public stopping}
\begin{table}[H]
\centering\caption{Bidirectional Strict comparisons, left minus right. Problem wins/losses/ties and draw wins/losses. Holm adjusts exact problem-level sign flips over both samples.}\label{tab:ftests}
\footnotesize\setlength{\tabcolsep}{3.1pt}
\begin{tabular}{@{}lllrrrrr@{}}\toprule
Sample & Left & Right & Task W/L/T & Draw W/L & pp [95\% CI] & $p$ & Holm\\
\midrule
Eval-355 & G32-FB & P2 & 16/36/180 & 87/207 & $-4.23\,[-7.28, -1.41]$ & 0.0048 & 0.1009\\
Eval-355 & G26 + FB-P2 & P2 & 2/1/229 & 16/8 & $+0.28\,[-0.57, 1.18]$ & 1.0000 & 1.0000\\
Eval-355 & G26-FB + FB-P2 & P2 & 21/26/185 & 86/141 & $-1.94\,[-4.37, 0.38]$ & 0.1202 & 1.0000\\
Eval-355 & G26 + FB-S2 & P2 & 1/3/228 & 8/24 & $-0.56\,[-1.70, 0.55]$ & 0.6250 & 1.0000\\
Eval-355 & Conf-Remask-32 & P2 & 1/48/183 & 8/316 & $-10.85\,[-14.20, -7.78]$ & $<0.0001$ & $<0.0001$\\
Eval-355 & Rand-Remask-50 & P2 & 1/51/180 & 4/310 & $-10.77\,[-14.04, -7.82]$ & $<0.0001$ & $<0.0001$\\
Eval-355 & Perturb-Fallback & P2 & 2/9/221 & 6/76 & $-2.46\,[-4.44, -0.83]$ & 0.0049 & 0.1009\\
Eval-355 & G26 + Conf-Q & P2 & 0/8/224 & 0/64 & $-2.25\,[-4.11, -0.77]$ & 0.0078 & 0.1406\\
Eval-355 & G26 + Conf-S & P2 & 0/8/224 & 0/70 & $-2.46\,[-4.39, -0.85]$ & 0.0078 & 0.1406\\
Eval-355 & G32-FB & G32 & 19/25/188 & 85/119 & $-1.20\,[-3.49, 1.09]$ & 0.3184 & 1.0000\\
Eval-355 & G26-FB + FB-P2 & G32-FB & 25/15/192 & 136/71 & $+2.29\,[0.00, 4.73]$ & 0.0630 & 0.8813\\
Eval-355 & G26 + FB-P2 & G26 + FB-S2 & 3/0/229 & 24/0 & $+0.85\,[0.00, 1.95]$ & 0.2500 & 1.0000\\
\midrule
Transfer-259 & G32-FB & P2 & 19/22/218 & 107/109 & $-0.10\,[-3.52, 3.33]$ & 0.9785 & 1.0000\\
Transfer-259 & G26 + FB-P2 & P2 & 0/1/258 & 0/8 & $-0.39\,[-1.16, 0.00]$ & 1.0000 & 1.0000\\
Transfer-259 & G26-FB + FB-P2 & P2 & 12/18/229 & 67/90 & $-1.11\,[-3.96, 1.79]$ & 0.4742 & 1.0000\\
Transfer-259 & G26 + FB-S2 & P2 & 1/1/257 & 8/8 & $+0.00\,[-1.16, 1.16]$ & 1.0000 & 1.0000\\
Transfer-259 & Conf-Remask-32 & P2 & 18/33/208 & 95/201 & $-5.12\,[-9.36, -0.92]$ & 0.0206 & 0.3288\\
Transfer-259 & Rand-Remask-50 & P2 & 15/54/190 & 52/270 & $-10.52\,[-14.24, -6.95]$ & $<0.0001$ & $<0.0001$\\
Transfer-259 & Perturb-Fallback & P2 & 3/12/244 & 7/60 & $-2.56\,[-4.54, -0.87]$ & 0.0054 & 0.1021\\
Transfer-259 & G26 + Conf-Q & P2 & 15/6/238 & 69/18 & $+2.46\,[0.39, 4.68]$ & 0.0249 & 0.3731\\
Transfer-259 & G26 + Conf-S & P2 & 3/3/253 & 15/24 & $-0.43\,[-2.08, 1.11]$ & 0.6250 & 1.0000\\
Transfer-259 & G32-FB & G32 & 17/22/220 & 87/93 & $-0.29\,[-3.23, 2.65]$ & 0.8755 & 1.0000\\
Transfer-259 & G26-FB + FB-P2 & G32-FB & 13/15/231 & 54/75 & $-1.01\,[-3.67, 1.59]$ & 0.4750 & 1.0000\\
Transfer-259 & G26 + FB-P2 & G26 + FB-S2 & 0/1/258 & 0/8 & $-0.39\,[-1.16, 0.00]$ & 1.0000 & 1.0000\\
\bottomrule\end{tabular}
\end{table}
\begin{table}[H]
\centering\caption{Increment after the same retry, eight draws. Gains count new Strict successes and Tasks counts the problems supplying them. Yield is the number of successes per 100 additional public checks.}\label{tab:fnest}
\footnotesize\setlength{\tabcolsep}{4pt}
\begin{tabular}{@{}lllrrrrr@{}}\toprule
Sample & Policy & Retry & Gains & Tasks & Checks & Yield & pp [95\% CI]\\
\midrule
Eval-355 & G26 + FB-P2 & G26 & 86 & 10 & 4526 & 1.90 & $+3.03\,[1.33, 5.11]$\\
Eval-355 & G26-FB + FB-P2 & G26-FB & 96 & 12 & 4669 & 2.06 & $+3.38\,[1.51, 5.55]$\\
Eval-355 & G26 + FB-S2 & G26 & 62 & 7 & 4898 & 1.27 & $+2.18\,[0.76, 4.08]$\\
Eval-355 & Perturb-Fallback & G26 & 8 & 3 & 2524 & 0.32 & $+0.28\,[0.00, 0.66]$\\
Eval-355 & G26 + Conf-Q & G26 & 14 & 2 & 5024 & 0.28 & $+0.49\,[0.00, 1.29]$\\
Eval-355 & G26 + Conf-S & G26 & 8 & 1 & 5048 & 0.16 & $+0.28\,[0.00, 0.87]$\\
Eval-355 & P2 & G26 & 78 & 9 & 4410 & 1.77 & $+2.75\,[1.09, 4.75]$\\
\midrule
Transfer-259 & G26 + FB-P2 & G26 & 68 & 11 & 1281 & 5.31 & $+3.28\,[1.40, 5.45]$\\
Transfer-259 & G26-FB + FB-P2 & G26-FB & 42 & 8 & 1274 & 3.30 & $+2.03\,[0.68, 3.72]$\\
Transfer-259 & G26 + FB-S2 & G26 & 76 & 12 & 1547 & 4.91 & $+3.67\,[1.64, 6.03]$\\
Transfer-259 & Perturb-Fallback & G26 & 23 & 10 & 1706 & 1.35 & $+1.11\,[0.43, 1.93]$\\
Transfer-259 & G26 + Conf-Q & G26 & 127 & 25 & 3280 & 3.87 & $+6.13\,[3.62, 8.93]$\\
Transfer-259 & G26 + Conf-S & G26 & 67 & 12 & 3379 & 1.98 & $+3.23\,[1.40, 5.36]$\\
Transfer-259 & P2 & G26 & 76 & 12 & 1285 & 5.91 & $+3.67\,[1.64, 6.03]$\\
\bottomrule\end{tabular}
\end{table}
G26 + FB-P2 versus P2 varies the message and line priority together. G26 + FB-P2 versus G26 + FB-S2 varies how proposals are generated under the same message. Neither isolates candidate order. The bidirectional tests in Table~\ref{tab:ftests} form one Holm family across both evaluation samples. Their intervals are pointwise.

\section{Remasking and Input Access}\label{app:remask}

\paragraph{Population and information.}
We take the original prompt, without feedback, and the same response tokens used for P2 in Appendix~\ref{app:feedback}. No remasking method sees a verified position, reference solution or augmented result. We keep the prompt and all untouched tokens fixed. The original failed draft is a sunk cost. We adapt confidence ranking~\citep{ref14}, random remasking~\citep{zhou2026random} and context perturbation~\citep{ref10} to these budgets. These variants test the respective mechanisms under shared constraints. The learned comparison below uses its own generation schedule.

\paragraph{Standalone policies.}
Conf-Remask-32 ranks the draft by the probability of each visible original token. One forward pass scores the intact draft and at most 31 refill its lowest quarter. Rand-Remask-50 samples half the positions uniformly without replacement, allowing 32 fill rounds and one check. Fractions round up.

\paragraph{Perturb-Fallback.}
After a failed G26 we score visible tokens, hide a random quarter of the context and rescore. At positions still visible, we take the smaller log probability assigned to the original token across views. We reopen a window of up to four positions starting one token before the minimum, shifted inward at a boundary. Two rounds refill this window from the unperturbed draft. Thus two scoring calls and at most two refill calls yield one additional candidate. No syntax filter or test outcome selects the site.

\paragraph{Matching P2's call and check caps.}
After a Base failure of G26, one intact pass ranks original tokens by increasing log probability, with ties in position order. Conf-Q reopens the lowest quarter, refills in two steps, then on failure restarts from the same draft and refills the same quarter in one step with independent noise. A second variant, Conf-S, first reopens the lowest position for one step and then the lowest two for two steps. This sensitivity check changes the region and the split of three refill calls between the candidates. Like P2, neither sees the failed retry as a new draft.

\paragraph{Sampling and accounting.}
We rank open positions by their largest untempered probability, with stable index ties, and allocate remainder positions to earlier rounds. We omit rounds with no positions to fill. Token sampling uses temperature 0.2. The standalone and perturbation policies pair exponential noise by round, draw lane and rank. A separate stream supplies excess slots. For Conf-Q and Conf-S, with the paired seed $s$ and lane $j$ in Appendix~\ref{app:controls}, candidate $a\in\{0,1\}$ uses $s+90000071+104729j+10007a$. We charge each policy all its own probes. A check counts the answer tested, including an unchanged answer.

\paragraph{Response tokens and reconstructed code.}
Table~\ref{tab:align} separates access from changes to available inputs. With no editable sequence the reconstructed standalone method fails by definition. Where both sequences exist, a change in tokenization, context or crop length can help or hurt. An unchanged crop is a negative control. The effect combines all of these input preparation choices.

\begin{table}[H]
\centering\caption{Raw token access on Transfer. Missing means that no source reconstruction was available. Changed and Same compare the resulting token sequences. Source and Raw are Strict successes. Differences and win/loss counts use Raw minus Source.}\label{tab:align}
\small\setlength{\tabcolsep}{4pt}
\begin{tabular}{@{}llrrrrrr@{}}\toprule
Policy & Crop & Drafts & Trials & Source & Raw & Draw W/L & pp [95\% CI]\\
\midrule
Conf-Remask-32 & Missing & 67 & 536 & 0 & 63 & 63/0 & $+11.75\,[4.48, 20.34]$\\
Conf-Remask-32 & Changed & 105 & 840 & 86 & 100 & 18/4 & $+1.67\,[-0.48, 4.52]$\\
Conf-Remask-32 & Same & 87 & 696 & 113 & 113 & 0/0 & $+0.00\,[0.00, 0.00]$\\
\midrule
Rand-Remask-50 & Missing & 67 & 536 & 0 & 28 & 28/0 & $+5.22\,[2.24, 8.58]$\\
Rand-Remask-50 & Changed & 105 & 840 & 46 & 60 & 21/7 & $+1.67\,[0.24, 3.33]$\\
Rand-Remask-50 & Same & 87 & 696 & 76 & 76 & 0/0 & $+0.00\,[0.00, 0.00]$\\
\midrule
Perturb-Fallback & Missing & 67 & 536 & 34 & 35 & 1/0 & $+0.19\,[0.00, 0.56]$\\
Perturb-Fallback & Changed & 105 & 840 & 144 & 136 & 0/8 & $-0.95\,[-2.38, 0.00]$\\
Perturb-Fallback & Same & 87 & 696 & 158 & 158 & 0/0 & $+0.00\,[0.00, 0.00]$\\
\bottomrule\end{tabular}
\end{table}

\subsection{What if P2 proposes no candidate?}
Table~\ref{tab:availability} partitions failed retries by the size of the P2 list after filtering. Both policies see the same failures. When the list is empty, the remasker has additional opportunities to test a program. When both can test two edits, overlap in their successes can conceal differences in which problems each solves. The strata are defined by the output of one method and are descriptive.

\begin{table}[H]
\centering\caption{Why does confidence remasking sometimes help? Among failed G26 retries we stratify by the number of eligible P2 candidates ($k$). P2 and Q count local Strict passes. Net and trial wins/losses compare Conf-Q with P2. The last columns count additional public checks. Each row counts distinct problems with a failed retry in that stratum. A problem can occur in multiple strata.}\label{tab:availability}
\footnotesize\setlength{\tabcolsep}{4pt}
\begin{tabular}{@{}lrrrrrrrrr@{}}\toprule
Sample & $k$ & Trials & Problems & P2 & Q & Net & W/L & P2 checks & Q checks\\
\midrule
Eval-355 & 0 & 95 & 12 & 0 & 0 & 0 & 0/0 & 0 & 190\\
Eval-355 & 1 & 362 & 45 & 8 & 6 & -2 & 0/2 & 362 & 720\\
Eval-355 & 2 & 2067 & 193 & 70 & 8 & -62 & 0/62 & 4048 & 4114\\
\midrule
Transfer-259 & 0 & 920 & 123 & 0 & 47 & 47 & 47/0 & 0 & 1782\\
Transfer-259 & 1 & 207 & 31 & 10 & 17 & 7 & 7/0 & 207 & 395\\
Transfer-259 & 2 & 579 & 80 & 66 & 63 & -3 & 15/18 & 1078 & 1103\\
\bottomrule\end{tabular}
\end{table}
\paragraph{Exploratory fallback.}
After examining this split, we evaluated a single rule on the same problems. Retain the G26 public gate. Charge for all P2 probes and any joint pass. If there is a valid candidate, keep the P2 policy unchanged, even if both edits fail. Otherwise, rank the visible tokens in one call and use the independent one-step refill from Conf-Q, skipping its two-step attempt. That refill starts from the original draft and uses its own noise, so it can be replayed independently of the other attempt. Check its output once. This branch costs at most $26+3+1+1+1=32$ calls. The other branch still uses at most three checks. This policy has two more calls available than P2. Its gain over P2 is nonnegative by construction.

\begin{table}[H]
\centering\caption{Exploratory one-step refill on an empty P2 list. Triggers count failed retries with no candidate. Added reports Strict passes beyond P2, Tasks the number of problems supplying those gains. The last columns compare the resulting policy with G32 in pp at the two execution limits. Intervals are pointwise and do not account for policy selection.}\label{tab:fill}
\footnotesize\setlength{\tabcolsep}{3.5pt}
\begin{tabular}{@{}lrrrrrrrr@{}}\toprule
Sample & Triggers & Added & Tasks & Calls & Checks & Strict \% & Net [95\% CI] & 30 s [95\% CI]\\
\midrule
Eval-355 & 95 & 0 & 0 & 29.61 & 2.59 & 11.69 & $+3.03\,[0.57, 5.74]$ & $+3.06\,[0.61, 5.78]$\\
Eval-302 & 87 & 0 & 0 & 29.61 & 2.61 & 10.84 & $+2.24\,[-0.28, 5.01]$ & $+2.28\,[-0.21, 5.04]$\\
Transfer-259 & 920 & 42 & 8 & 29.78 & 2.06 & 20.46 & $+1.83\,[-1.64, 5.31]$ & $+1.83\,[-1.64, 5.31]$\\
Transfer-73 & 212 & 20 & 5 & 28.89 & 1.75 & 43.66 & $+1.54\,[-7.36, 10.45]$ & $+1.54\,[-7.36, 10.45]$\\
\bottomrule\end{tabular}
\end{table}

\subsection{Reopening tokens with learned scores}
We also evaluate two learned checkpoints, RemeDi-Instruct and RemeDi-RL~\citep{ref3}, on all 224 EvalPlus-covered MBPP test problems. We use one greedy completion per problem and one public check. The prompts include public examples. Within each checkpoint both decoders use the same learned scoring head. The fixed decoder retains every revealed position and reveals the highest-scoring remaining tokens. The other ranks the entire block, so a previously visible token can be masked again. The target number visible rises by one per step.

Each block has 32 positions and 32 steps, followed by one cache update. We check the end token at block boundaries with a maximum length of 1024. With $b$ blocks this costs $1+33b$ calls including prompt prefill. We score these completions with the same extractor and tests as above. Table~\ref{tab:learned} also isolates the 127 MBPP problems represented in Eval. These programs were generated directly from prompts. The valid comparison is within a checkpoint at fixed scoring. A direct ranking against P2 would confound the model, prompt, population and call budget.

\begin{table}[H]
\centering\caption{Allowing learned remasking at fixed position scores. All covers MBPP test problems with augmented tests. Eval restricts to tasks shared with the instruction-model failures. Each cell compares one completion per problem. Calls are means, Strict columns are success counts, and differences are in pp. R allows reopening and F keeps writes fixed.}\label{tab:learned}
\footnotesize\setlength{\tabcolsep}{3.5pt}
\begin{tabular}{@{}llrrrrrrr@{}}\toprule
Checkpoint & Tasks & $n$ & Calls F & Calls R & Strict F & Strict R & W/L/T & R minus F [95\% CI]\\
\midrule
RemeDi-Instruct & All & 224 & 210.64 & 210.64 & 109 & 110 & 1/0/223 & $+0.45\,[0.00, 1.34]$\\
RemeDi-Instruct & Eval & 127 & 229.66 & 229.66 & 39 & 40 & 1/0/126 & $+0.79\,[0.00, 2.36]$\\
\midrule
RemeDi-RL & All & 224 & 153.33 & 152.74 & 120 & 122 & 3/1/220 & $+0.89\,[-0.89, 2.68]$\\
RemeDi-RL & Eval & 127 & 174.83 & 173.54 & 47 & 48 & 2/1/124 & $+0.79\,[-1.57, 3.94]$\\
\bottomrule\end{tabular}
\end{table}

Table~\ref{tab:learnedaudit} decomposes these small net shifts at the event and program levels. Reopening occurs on all 224 tasks for both checkpoints, yet 99.86\% and 99.90\% of re-revealed tokens copy the previously written token back (flip rates of 0.14\% for RemeDi-Instruct and 0.10\% for RemeDi-RL). Even when reopening modifies the extracted program on a completion that failed Strict under fixed-order decoding, most edited programs still fail (1/9 repaired for RemeDi-Instruct and 3/16 for RemeDi-RL, with 0 and 1 regressions on passing completions). Learned position scoring alone therefore neither eliminates copy persistence nor guarantees a working replacement once a token changes.

\begin{table}[H]
\centering\caption{Token-level reopening audit on the completions in Table~\ref{tab:learned}. Re-reveals and Flips sum events under the reopening decoder (R), with Flip \% equal to Flips divided by Re-reveals. Code $\Delta$ counts tasks whose extracted program differs from the fixed-order decoder (F). Fail F counts tasks failing Strict under F, Fail $\Delta$ the subset whose extracted code changes under R, and Fix/Break the resulting Strict gains and losses.}\label{tab:learnedaudit}
\footnotesize\setlength{\tabcolsep}{3.5pt}
\begin{tabular}{@{}llrrrrrrr@{}}\toprule
Checkpoint & Tasks & Re-reveals & Flips & Flip \% & Code $\Delta$ & Fail F & Fail $\Delta$ & Fix/Break\\
\midrule
RemeDi-Instruct & All & 24,549 & 34 & 0.14 & 10 & 115 & 9 & 1/0\\
RemeDi-Instruct & Eval & 14,739 & 23 & 0.16 & 8 & 88 & 7 & 1/0\\
\midrule
RemeDi-RL & All & 40,352 & 40 & 0.10 & 17 & 104 & 16 & 3/1\\
RemeDi-RL & Eval & 26,292 & 26 & 0.10 & 12 & 80 & 11 & 2/1\\
\bottomrule\end{tabular}
\end{table}

\section{When Priority Depends on the Penalty}\label{app:coupled}
\paragraph{Fixed-order positive control.}
We first reran natural decoding and the direct $\lambda=2$ intervention on 403 drafts. All 1,389 directly checked program hashes matched the original replay. We then used three fresh masks per site on each Diag-84 draft, once at the known position and once at the blind locator's first choice. These are two paired interventions on the same drafts. When the sites coincide we still report both estimands separately. The three masks hide the target and keep one of the four position groups visible. Both arms use the same initial masked state, round quotas and Dream offset.

\paragraph{What changes.}
The fixed arm ranks by the largest unmodified softmax probability and then penalizes the original at the target. The coupled arm subtracts $\lambda$ from that logit before recomputing the target's normalized confidence and position rank at every round until commitment. Both preserve the original winner on an exact tie and use stable position order. We memoize identical states at a fixed batch shape. The fixed arm matches the threshold rule on all 3,024 dose comparisons. This tests the implementation as well as the endpoint calculation.

\begin{table}[H]
\centering\caption{Counts (percent of masks). Rank and Set count any first divergence in live position order and in the selected set. Step counts a different target round. Path counts a different write history. Miss compares the extracted hash with the fixed threshold prediction. Outside excludes both fixed endpoint programs.}\label{tab:brank}
\footnotesize\setlength{\tabcolsep}{3pt}
\begin{tabular}{@{}llrrrrrrr@{}}\toprule
Site & $\lambda$ & $n$ & Rank & Set & Step & Path & Miss & Outside\\
\midrule
Known & 0 & 252 & 0 (0.0) & 0 (0.0) & 0 (0.0) & 0 (0.0) & 0 (0.0) & 0 (0.0)\\
Known & 1 & 252 & 237 (94.0) & 82 (32.5) & 82 (32.5) & 82 (32.5) & 7 (2.8) & 7 (2.8)\\
Known & 2 & 252 & 241 (95.6) & 132 (52.4) & 132 (52.4) & 132 (52.4) & 10 (4.0) & 9 (3.6)\\
Known & 4 & 252 & 243 (96.4) & 167 (66.3) & 167 (66.3) & 167 (66.3) & 22 (8.7) & 16 (6.3)\\
Known & 8 & 252 & 244 (96.8) & 169 (67.1) & 169 (67.1) & 169 (67.1) & 58 (23.0) & 34 (13.5)\\
Known & $\infty$ & 252 & 244 (96.8) & 169 (67.1) & 169 (67.1) & 169 (67.1) & 68 (27.0) & 65 (25.8)\\
Blind & 0 & 252 & 0 (0.0) & 0 (0.0) & 0 (0.0) & 0 (0.0) & 0 (0.0) & 0 (0.0)\\
Blind & 1 & 252 & 215 (85.3) & 45 (17.9) & 45 (17.9) & 45 (17.9) & 4 (1.6) & 4 (1.6)\\
Blind & 2 & 252 & 223 (88.5) & 87 (34.5) & 87 (34.5) & 87 (34.5) & 12 (4.8) & 8 (3.2)\\
Blind & 4 & 252 & 232 (92.1) & 125 (49.6) & 125 (49.6) & 125 (49.6) & 31 (12.3) & 22 (8.7)\\
Blind & 8 & 252 & 233 (92.5) & 131 (52.0) & 131 (52.0) & 131 (52.0) & 35 (13.9) & 26 (10.3)\\
Blind & $\infty$ & 252 & 234 (92.9) & 131 (52.0) & 131 (52.0) & 131 (52.0) & 39 (15.5) & 39 (15.5)\\
\bottomrule\end{tabular}
\end{table}

\paragraph{Distinct histories.}
We count trajectories by the positions and tokens written in each round, ignoring permutations within a simultaneous write. We count programs by the hash after code extraction. Different trajectories can give the same visible code. Counts on this grid are lower bounds over the full penalty continuum. With $\lambda\in \{0,1,2,4,8,\infty\}$ we find 313/504 pairs with more than two histories and 44/504 with more than two programs. A six-point grid cannot attain the continuum ceiling of 16 histories from Proposition~\ref{prop:coupled}. Each program is a deterministic function of a history, and each binary endpoint is a further projection.

\begin{table}[H]
\centering\caption{Number of site--mask pairs producing exactly the indicated number of distinct programs or write histories over the six doses.}\label{tab:bbreadth}
\footnotesize\setlength{\tabcolsep}{5pt}
\begin{tabular}{@{}llrrrrrrrrr@{}}\toprule
Site & Order & Unit & $n$ & 1 & 2 & 3 & 4 & 5 & 6 & $>2$\\
\midrule
Known & fixed & programs & 252 & 27 & 225 & 0 & 0 & 0 & 0 & 0\\
Known & fixed & trajectories & 252 & 24 & 228 & 0 & 0 & 0 & 0 & 0\\
Known & coupled & programs & 252 & 29 & 196 & 25 & 2 & 0 & 0 & 27\\
Known & coupled & trajectories & 252 & 20 & 49 & 71 & 79 & 29 & 4 & 183\\
Blind & fixed & programs & 252 & 55 & 197 & 0 & 0 & 0 & 0 & 0\\
Blind & fixed & trajectories & 252 & 55 & 197 & 0 & 0 & 0 & 0 & 0\\
Blind & coupled & programs & 252 & 48 & 187 & 14 & 3 & 0 & 0 & 17\\
Blind & coupled & trajectories & 252 & 30 & 92 & 77 & 41 & 11 & 1 & 130\\
\bottomrule\end{tabular}
\end{table}

\subsection{Execution under coupled priority}
Base uses 84 drafts and Strict uses the 39 with augmented coverage. We average each draft's three paired masks and resample problem clusters within each benchmark split, co-clustering models. The reported intervals are pointwise across the grid. A missed program hash need not change either test outcome. Across the grid, absolute changes reach 1.98 pp for Base and 1.71 pp for Strict. Every paired interval includes zero. This does not establish equivalence. In particular, a zero-width interval reflects no variation in observed problem differences. We do not select a penalty by its measured success.
\begin{table}[H]
\centering\caption{Primary and extended execution. F and C denote fixed and coupled pass rates in percent. Paired C minus F differences in pp with 95\% intervals. Each row uses 252 base and 117 strict mask trials.}\label{tab:bperf}
\footnotesize\setlength{\tabcolsep}{4pt}
\begin{tabular}{@{}llrrrrrr@{}}\toprule
Site & $\lambda$ & Base F & Base C & Base change & Strict F & Strict C & Strict change\\
\midrule
Known & 0 & 7.14 & 7.14 & $0.00\;[0.00, 0.00]$ & 7.69 & 7.69 & $0.00\;[0.00, 0.00]$\\
Known & 1 & 8.33 & 8.33 & $0.00\;[-1.18, 1.18]$ & 9.40 & 9.40 & $0.00\;[0.00, 0.00]$\\
Known & 2 & 11.11 & 10.71 & $-0.40\;[-2.41, 1.16]$ & 11.97 & 11.97 & $0.00\;[0.00, 0.00]$\\
Known & 4 & 18.25 & 17.06 & $-1.19\;[-3.10, 0.00]$ & 17.09 & 17.09 & $0.00\;[0.00, 0.00]$\\
Known & 8 & 31.35 & 30.16 & $-1.19\;[-4.76, 2.38]$ & 20.51 & 22.22 & $+1.71\;[0.00, 5.41]$\\
Known & $\infty$ & 41.27 & 43.25 & $+1.98\;[-2.50, 6.83]$ & 21.37 & 22.22 & $+0.85\;[-3.33, 5.41]$\\
Blind & 0 & 7.54 & 7.54 & $0.00\;[0.00, 0.00]$ & 8.55 & 8.55 & $0.00\;[0.00, 0.00]$\\
Blind & 1 & 8.73 & 8.73 & $0.00\;[0.00, 0.00]$ & 10.26 & 10.26 & $0.00\;[0.00, 0.00]$\\
Blind & 2 & 11.51 & 11.90 & $+0.40\;[0.00, 1.25]$ & 12.82 & 12.82 & $0.00\;[0.00, 0.00]$\\
Blind & 4 & 12.70 & 12.70 & $0.00\;[-1.19, 1.19]$ & 12.82 & 12.82 & $0.00\;[0.00, 0.00]$\\
Blind & 8 & 16.67 & 16.67 & $0.00\;[-1.19, 1.19]$ & 15.38 & 15.38 & $0.00\;[0.00, 0.00]$\\
Blind & $\infty$ & 19.44 & 18.65 & $-0.79\;[-2.44, 0.77]$ & 15.38 & 14.53 & $-0.85\;[-2.70, 0.00]$\\
\bottomrule\end{tabular}
\end{table}

\paragraph{From histories to programs.}
The priority replay evaluated 494 distinct programs within drafts. Of these, 1 triggered extended execution and 0 changed a pass indicator. All entries of the paired execution table are therefore identical under the extended limit. Under fixed priority, the ban changes $228/252$ (90.48\%) known-site write histories but only 225 extracted programs. At blind sites the corresponding counts are $197/252$ (78.17\%) histories and 197 programs. Extraction can discard changes to the written sequence.

\section{Attributing Local Recovery}\label{app:controls}
\subsection{Fixed lists and public stopping}
We compute joint logits for 492 drafts with eligible sites and keep 122 without sites in the denominator. The search uses public outcomes only. For analysis we score all candidates, including those that a public pass would preempt. Independent reconstruction of 614 P2 lists and execution of 850 distinct programs within drafts agree on all candidates and Base and Strict labels. These counterfactual checks are excluded from the cost of the deployed stopping rule.

\paragraph{Generating the controls.}
P2-Sweep enumerates the distinct winners as a shared penalty crosses the margins in \S\ref{sec:parallel}. Joint-Top2 orders pairs by $\ell_1(t_1)+\ell_2(t_2)$, the sum of unpenalized log probabilities from the same joint mask. Summing logits gives the same order. We enumerate the Cartesian product lazily, breaking ties lexicographically by token ID in site order. We continue until two valid distinct changes remain or the vocabulary is exhausted. This score combines marginal predictions and makes no claim to a learned joint probability over token pairs.

Single-Site-2 takes the highest-scoring valid non-original replacement at each site while keeping the other original. We order these programs by increasing original-minus-replacement margin, then by site. All methods exclude mask and undecodable tokens, empty extractions, syntax errors, unchanged programs and duplicate hashes. Each uses its one-dimensional rule when only one site exists and skips editing when none exists. The first public pass ends search, even if it fails Strict scoring.

\begin{table}[H]
\centering\caption{Bidirectional Strict comparisons. P2 minus row, eight draws. Exact sign flips of problem totals with Holm adjustment across this table.}\label{tab:tests}
\small\setlength{\tabcolsep}{5pt}
\begin{tabular}{@{}llrrrrr@{}}\toprule
Sample & Comparator & Task W/L/T & Draw W/L & pp [95\% CI] & $p$ & Holm\\
\midrule
Eval-355 & G32 & 25/15/192 & 161/75 & $+3.03\,[0.57, 5.74]$ & 0.0207 & 0.1862\\
Eval-355 & Joint-Top2 & 2/0/230 & 16/0 & $+0.56\,[0.00, 1.42]$ & 0.5000 & 1.0000\\
Eval-355 & Single-Site-2 & 3/0/229 & 24/0 & $+0.85\,[0.00, 1.95]$ & 0.2500 & 1.0000\\
Eval-302 & G32 & 19/13/168 & 119/65 & $+2.24\,[-0.28, 5.01]$ & 0.1031 & 0.8248\\
Eval-302 & Joint-Top2 & 2/0/198 & 16/0 & $+0.66\,[0.00, 1.67]$ & 0.5000 & 1.0000\\
Eval-302 & Single-Site-2 & 3/0/197 & 24/0 & $+0.99\,[0.00, 2.29]$ & 0.2500 & 1.0000\\
Transfer-259 & G32 & 18/21/220 & 88/92 & $-0.19\,[-3.33, 2.90]$ & 0.9279 & 1.0000\\
Transfer-259 & Joint-Top2 & 0/1/258 & 0/6 & $-0.29\,[-0.87, 0.00]$ & 1.0000 & 1.0000\\
Transfer-259 & Single-Site-2 & 0/1/258 & 0/8 & $-0.39\,[-1.16, 0.00]$ & 1.0000 & 1.0000\\
\bottomrule\end{tabular}
\end{table}
\begin{table}[H]
\centering\caption{Original minus reversed P2 order, eight draws. Pairs counts reached lists with two valid candidates. Strict changes only for discordant public passes. Checks gives the mean difference per trial. Holm covers this table.}\label{tab:reverse}
\footnotesize\setlength{\tabcolsep}{4pt}
\begin{tabular}{@{}lrrrrrrrr@{}}\toprule
Sample & Trials & Pairs & Task W/L/T & Draw W/L & pp [95\% CI] & Checks & $p$ & Holm\\
\midrule
Eval-355 & 2840 & 2067 & 0/0/232 & 0/0 & $+0.00\,[0.00, 0.00]$ & $-0.02$ & 1.0000 & 1.0000\\
Eval-302 & 2416 & 1754 & 0/0/200 & 0/0 & $+0.00\,[0.00, 0.00]$ & $0.00$ & 1.0000 & 1.0000\\
Transfer-259 & 2072 & 579 & 0/1/258 & 0/7 & $-0.34\,[-1.01, 0.00]$ & $-0.03$ & 1.0000 & 1.0000\\
Transfer-233 & 1864 & 508 & 0/1/232 & 0/7 & $-0.38\,[-1.13, 0.00]$ & $-0.03$ & 1.0000 & 1.0000\\
Transfer-73 & 584 & 127 & 0/1/72 & 0/7 & $-1.20\,[-3.60, 0.00]$ & $-0.07$ & 1.0000 & 1.0000\\
\bottomrule\end{tabular}
\end{table}
Averaging each list over its two orders (counting a singleton twice) gives a symmetric comparison of candidate content. On Eval the P2 minus Joint-Top2 difference under this averaging is $+0.70$ pp. Subtracting it from the observed difference gives $-0.14$ pp attributable to the two policies' order choices together. Reversing P2 alone leaves its Strict outcomes on Eval unchanged. An interval of zero width indicates no observed variation in problem differences.

\paragraph{Inference.}
For each bidirectional comparison in these tables we sum paired changes over both models and all draws within problem. Conditional on their absolute values we enumerate the distribution of signed sums by convolution and take both tails, including equality. A bootstrap interval and a conditional test need not agree. W/L/T uses the sign of the problem sum. A small number of discordant problems limits precision even after increasing draws.
The P2 comparisons against three alternatives on Eval, its diagnostic-free subset and Transfer form one Holm family. The routing rules, the feedback and remasking comparisons and the net effects across original-width budgets form separate families. Each family includes all its reported tests including overlapping subsets. Comparisons in which a policy can only add successes are descriptive.

\subsection{What is in the candidate list?}
\begin{table}[H]
\centering\caption{Ceiling on ordering a fixed list. Lists counts drafts containing any Strict pass. Other counts use draft--draw pairs. Fail is the number of failed public retries, Reach the subset with any candidate, Oracle the subset with any Strict pass. Lost counts passes preempted by a Base-only edit, Gain the realized recovery and Cost the net loss from G32 to G26. Ceiling is Oracle minus Cost per trial, in pp.}\label{tab:support}
\small\setlength{\tabcolsep}{4.5pt}
\begin{tabular}{@{}lrrrrrrrr@{}}\toprule
Sample & Lists & Fail & Reach & Oracle & Lost & Gain & Cost & Ceiling [95\% CI]\\
\midrule
Eval-355 & 13 & 2524 & 2429 & 78 & 0 & 78 & -8 & $+3.03\,[0.57, 5.74]$\\
Eval-302 & 7 & 2146 & 2059 & 40 & 0 & 40 & -14 & $+2.24\,[-0.28, 5.01]$\\
Transfer-259 & 18 & 1706 & 786 & 83 & 7 & 76 & 80 & $+0.14\,[-2.99, 3.33]$\\
Transfer-233 & 17 & 1514 & 708 & 78 & 7 & 71 & 85 & $-0.38\,[-3.81, 3.06]$\\
Transfer-73 & 12 & 364 & 152 & 48 & 7 & 41 & 52 & $-0.68\,[-9.08, 7.71]$\\
\bottomrule\end{tabular}
\end{table}
The ceiling retains the same retry, public gate and candidate list. It can only move a Strict pass to the front of a reached list. In particular it cannot make a new candidate available. No Base-only G26 pass preempts a Strict-passing P2 edit on these samples. With compact retries on Transfer-73, the best order could recover 48 Strict passes against a retry cost of 52. The interval quantifies uncertainty across tasks, so a negative sample ceiling need not hold on a new population.

\paragraph{Does the final joint substitution matter?}
When both original tokens win without a penalty, the last path changes both. Dropping this final output without replacement can only remove a success. The unrestricted deletion also counts drafts where one or both tokens would already change under ordinary joint decoding. We identify the last path before comparing extracted text, since two paths can produce the same program.

\begin{table}[H]
\centering\caption{Strict increment from retaining the last two-site output. Both copy restricts to joint masks where both original tokens win naturally. Checks counts trials reaching this output, Tasks counts problems with gains, and Yield gives gains per 100 such checks.}\label{tab:deletion}
\small\setlength{\tabcolsep}{4pt}
\begin{tabular}{@{}llrrrrrr@{}}\toprule
Sample & Subset & Trials & Checks & Gains & Tasks & pp [95\% CI] & Yield\\
\midrule
Eval-355 & All & 2840 & 2191 & 30 & 4 & $+1.06\,[0.21, 2.18]$ & 1.37\\
Eval-355 & Both copy & 2272 & 1756 & 16 & 2 & $+0.70\,[0.00, 1.79]$ & 0.91\\
\midrule
Eval-302 & All & 2416 & 1915 & 24 & 3 & $+0.99\,[0.00, 2.29]$ & 1.25\\
Eval-302 & Both copy & 2016 & 1599 & 16 & 2 & $+0.79\,[0.00, 2.01]$ & 1.00\\
\midrule
Transfer-259 & All & 2072 & 582 & 0 & 0 & $+0.00\,[0.00, 0.00]$ & 0.00\\
Transfer-259 & Both copy & 432 & 317 & 0 & 0 & $+0.00\,[0.00, 0.00]$ & 0.00\\
\bottomrule\end{tabular}
\end{table}
\begin{table}[H]
\centering\caption{Compact retries, eight draws. Strict rates (\%) for each policy, with J for Joint-Top2 and L for Single-Site-2. The last columns decompose the net effect (pp) and show its sample standard deviation over draw indices.}\label{tab:split}
\small\setlength{\tabcolsep}{4pt}
\begin{tabular}{@{}lrrrrrrrrrr@{}}\toprule
Sample & G32 & G26 & P2 & J & L & Gated & Short & Local & Net & SD\\
\midrule
Eval-355 & 8.66 & 8.94 & 11.69 & 11.13 & 10.85 & 11.69 & $+0.28$ & $+2.75$ & $+3.03$ & 0.83\\
Eval-302 & 8.61 & 9.19 & 10.84 & 10.18 & 9.85 & 10.84 & $+0.58$ & $+1.66$ & $+2.24$ & 0.70\\
\midrule
Transfer-259 & 18.63 & 14.77 & 18.44 & 18.73 & 18.82 & 19.26 & $-3.86$ & $+3.67$ & $-0.19$ & 1.53\\
Transfer-233 & 20.23 & 15.67 & 19.47 & 19.80 & 19.90 & 20.39 & $-4.56$ & $+3.81$ & $-0.75$ & 1.79\\
Transfer-73 & 42.12 & 33.22 & 40.24 & 40.24 & 40.24 & 41.61 & $-8.90$ & $+7.02$ & $-1.88$ & 2.63\\
\midrule
LLaDA & 8.71 & 8.35 & 10.60 & 10.60 & 10.13 & 10.60 & $-0.36$ & $+2.25$ & $+1.90$ & 1.04\\
Dream & 8.59 & 9.81 & 13.28 & 11.89 & 11.89 & 13.28 & $+1.22$ & $+3.47$ & $+4.69$ & 1.03\\
\bottomrule\end{tabular}
\end{table}

\paragraph{Pairing and scope.}
For problem number $u$ (MBPP identifier or HumanEval index plus 10000), the base seed is $2612163210+u$ for the instruction models or $2612164500+u$ for Dream-Coder. For draw $d$ add $1000003\lfloor d/2\rfloor$ to get $s$ and take lane $j=d\bmod 2$. The second 16-step retry uses the lane two rows later. Pair G26 and G32 by round, rank and vocabulary entry. Common noise need not produce identical trajectories. The site and candidate lists in the deterministic search remain fixed across retries.

\subsection{How concentrated is recovery?}
\begin{table}[H]
\centering\caption{Additional successes after G26 (eight draws). Trials count draft--draw pairs, Tasks counts problems with gains, and Yield is the number of Strict gains per 100 extra checks. Clusters are whole problems.}\label{tab:increment}
\small\setlength{\tabcolsep}{5pt}
\begin{tabular}{@{}lrrrrrr@{}}\toprule
Sample & Trials & Gains & Tasks & Local pp [95\% CI] & Checks & Yield\\
\midrule
Eval-355 & 2840 & 78 & 9 & $+2.75\,[1.09, 4.75]$ & 4410 & 1.77\\
Eval-302 & 2416 & 40 & 4 & $+1.66\,[0.32, 3.56]$ & 3797 & 1.05\\
Transfer-259 & 2072 & 76 & 12 & $+3.67\,[1.64, 6.03]$ & 1285 & 5.91\\
Transfer-233 & 1864 & 71 & 11 & $+3.81\,[1.66, 6.33]$ & 1141 & 6.22\\
Transfer-73 & 584 & 41 & 6 & $+7.02\,[1.88, 13.18]$ & 226 & 18.14\\
LLaDA & 1688 & 38 & 5 & $+2.25\,[0.47, 4.50]$ & 2604 & 1.46\\
Dream & 1152 & 40 & 5 & $+3.47\,[0.69, 6.94]$ & 1806 & 2.21\\
\bottomrule\end{tabular}
\end{table}
On Eval-302 the four problems that yield any local gain are MBPP/87 (8), MBPP/162 (8), MBPP/240 (16), MBPP/312 (8). Removing one problem at a time gives a recovery range of 1.00 to 1.67 pp. This sensitivity analysis retains all remaining draws and both checkpoints for each remaining problem. It cannot measure variation from drawing a new collection of problems.

\paragraph{Which rule used a disjoint development set?}
A preliminary policy chooses \emph{between} an edit and G26. On Policy-Dev (402 training and validation failures on 260 problems), we evaluated a threshold on the highest two-view score $S$. Above the threshold we take the first valid single edit, otherwise G26. We tried $0,0.5,1,2,3,-0.5,-1,-2,-3$ and both constant choices. We selected by Base success alone, with always retry first in tie order. The chosen rule, $S>3$, edited 22 drafts and passed 80 of 804 paired trials against 78 for always retry. On Eval-302 over eight draws it routes 15 drafts to direct editing and passes Strict on 206 trials versus 208 for G32 ($-0.08\,[-2.07, 1.94]$ pp). This rule budgets six calls for probes before the decision.

\paragraph{What did the failure gates test?}
Early development results motivated trying the retry first. We chose the parallel P2 rule after examining sequential search on Eval and before inspecting Dream-Coder outcomes. Its evaluation on the instruction models is therefore exploratory. We set the two failure gates after inspecting two paired draws on both evaluation samples. Their remaining six draws change only retry noise on already observed problems (Table~\ref{tab:gates}). The primary gate routes Empty and SyntaxError cases to G32. The secondary gate uses P2 only for AssertionError. Transfer-233 excludes diagnostic problems and Transfer-73 excludes Eval and diagnostic problems. Problem disjointness across samples does not make the gate comparison prospective.

\begin{table}[H]
\centering\caption{Routing versus G32. Calls, checks, problem W/L/T and two-sided paired sign tests (ties excluded) use all eight draws. Both effects are in pp with pointwise 95\% intervals. The second uses only draws made after fixing the rules. Holm covers the displayed tests.}\label{tab:gates}
\footnotesize\setlength{\tabcolsep}{3pt}
\begin{tabular}{@{}llrrrrrrr@{}}\toprule
Sample & Rule & Calls & Checks & W/L/T & All draws & Later draws & $p$ & Holm\\
\midrule
Eval-355 & Primary & 29.57 & 2.54 & 25/15/192 & $+3.03\,[0.57, 5.74]$ & $+2.96\,[0.45, 5.73]$ & 0.1539 & 1.0000\\
Eval-355 & Assert & 30.16 & 2.17 & 20/11/201 & $+2.50\,[0.38, 4.89]$ & $+2.44\,[0.25, 4.87]$ & 0.1496 & 1.0000\\
\midrule
Eval-302 & Primary & 29.57 & 2.56 & 19/13/168 & $+2.24\,[-0.28, 5.01]$ & $+2.15\,[-0.39, 4.95]$ & 0.3771 & 1.0000\\
Eval-302 & Assert & 30.18 & 2.18 & 15/9/176 & $+1.90\,[-0.25, 4.28]$ & $+1.88\,[-0.32, 4.27]$ & 0.3075 & 1.0000\\
\midrule
Transfer-259 & Primary & 30.55 & 1.48 & 10/10/239 & $+0.63\,[-1.45, 2.70]$ & $+0.77\,[-1.29, 2.90]$ & 1.0000 & 1.0000\\
Transfer-259 & Assert & 31.35 & 1.29 & 5/3/251 & $+0.87\,[-0.10, 2.17]$ & $+0.77\,[-0.26, 2.12]$ & 0.7266 & 1.0000\\
\midrule
Transfer-233 & Primary & 30.56 & 1.46 & 7/10/216 & $+0.16\,[-1.98, 2.41]$ & $+0.36\,[-1.79, 2.58]$ & 0.6291 & 1.0000\\
Transfer-233 & Assert & 31.39 & 1.28 & 3/3/227 & $+0.70\,[-0.27, 2.09]$ & $+0.57\,[-0.43, 2.00]$ & 1.0000 & 1.0000\\
\midrule
Transfer-73 & Primary & 30.20 & 1.31 & 1/5/67 & $-0.51\,[-3.77, 3.25]$ & $-0.23\,[-3.42, 3.42]$ & 0.2188 & 1.0000\\
Transfer-73 & Assert & 31.41 & 1.17 & 1/2/70 & $+0.86\,[-1.20, 4.11]$ & $+0.68\,[-1.60, 3.88]$ & 1.0000 & 1.0000\\
\bottomrule\end{tabular}
\end{table}

\subsection{Separating response width from the step budget}\label{app:width}
We compare two step budgets with the original number of response slots in each draft, retaining the repair sampler and the same prompt. For each draw the schedules share an exponential noise tensor indexed by round, position rank and vocabulary entry, using $\lceil w/26\rceil$ ranks at width $w$. We fill every slot, distributing extras to the first rounds, and truncate at the end token before extracting code. Comparisons across widths share the draw key, but tensor dimensions may differ. The longer setting isolates the effect of more steps at the restored width. It does not reproduce the temperature or block schedule of initial generation.

\begin{table}[H]
\centering\caption{Width and step sensitivity in pp. The first two intervals compare original with compact width for G32 and for G26 with P2. The third compares the net editing effect at 64 versus 32 calls at original width. The last columns count recovered Strict passes and the problems supplying them after the shorter retry at each original-width budget.}\label{tab:widthchange}
\footnotesize\setlength{\tabcolsep}{4pt}
\begin{tabular}{@{}lrrrrr@{}}\toprule
Sample & Width, G32 & Width, edit & Net change & After G26 & After G58\\
\midrule
Eval-355 & $-6.16\,[-8.78, -3.69]$ & $-5.95\,[-8.43, -3.68]$ & $+0.04\,[-1.69, 1.74]$ & 101/12 & 90/12\\
Eval-302 & $-6.13\,[-8.99, -3.38]$ & $-6.75\,[-9.60, -4.10]$ & $+0.04\,[-1.88, 1.92]$ & 54/6 & 46/6\\
Transfer-259 & $-14.91\,[-19.06, -10.86]$ & $-9.85\,[-13.27, -6.71]$ & $-2.70\,[-6.13, 0.68]$ & 115/16 & 105/16\\
Transfer-73 & $-34.25\,[-44.69, -23.97]$ & $-19.69\,[-27.91, -12.16]$ & $-5.99\,[-15.41, 3.42]$ & 67/10 & 64/10\\
LLaDA & $-7.11\,[-10.25, -4.27]$ & $-5.63\,[-8.53, -2.96]$ & $-0.65\,[-2.84, 1.48]$ & 53/7 & 42/7\\
Dream & $-4.77\,[-9.20, -0.43]$ & $-6.42\,[-10.68, -2.60]$ & $+1.04\,[-1.48, 3.91]$ & 48/6 & 48/6\\
\bottomrule\end{tabular}
\end{table}

\begin{table}[H]
\centering\caption{Initial response width and two step budgets. Full and Short are Strict rates (\%) for $n$ and $n-6$ steps. Edit is the shorter retry with P2. Full and Short use one check and one call per step. Calls and Checks are means for Edit. Retry and Local are Short minus Full and Edit minus Short, in pp. Net compares Edit with Full.}\label{tab:width}
\footnotesize\setlength{\tabcolsep}{3.4pt}
\begin{tabular}{@{}lrrrrrrrrr@{}}\toprule
Sample & $n$ & Full & Short & Edit & Calls & Checks & Retry & Local & Net pp [95\% CI]\\
\midrule
Eval-355 & 32 & 2.50 & 2.18 & 5.74 & 29.87 & 2.70 & $-0.32$ & $+3.56$ & $+3.24\,[0.97, 5.78]$\\
Eval-355 & 64 & 5.07 & 5.18 & 8.35 & 61.74 & 2.64 & $+0.11$ & $+3.17$ & $+3.27\,[1.10, 5.67]$\\
\midrule
Eval-302 & 32 & 2.48 & 1.86 & 4.10 & 29.89 & 2.73 & $-0.62$ & $+2.24$ & $+1.61\,[-0.57, 4.08]$\\
Eval-302 & 64 & 4.68 & 4.43 & 6.33 & 61.77 & 2.68 & $-0.25$ & $+1.90$ & $+1.66\,[-0.42, 3.96]$\\
\midrule
Transfer-259 & 32 & 3.72 & 3.04 & 8.59 & 29.41 & 1.75 & $-0.68$ & $+5.55$ & $+4.87\,[1.74, 8.20]$\\
Transfer-259 & 64 & 11.00 & 8.11 & 13.18 & 61.14 & 1.70 & $-2.90$ & $+5.07$ & $+2.17\,[-1.30, 5.69]$\\
\midrule
Transfer-73 & 32 & 7.88 & 9.08 & 20.55 & 29.16 & 1.61 & $+1.20$ & $+11.47$ & $+12.67\,[4.62, 21.23]$\\
Transfer-73 & 64 & 23.12 & 18.84 & 29.79 & 60.68 & 1.54 & $-4.28$ & $+10.96$ & $+6.68\,[-2.40, 15.92]$\\
\midrule
LLaDA & 32 & 1.60 & 1.84 & 4.98 & 29.89 & 2.66 & $+0.24$ & $+3.14$ & $+3.38\,[0.95, 6.10]$\\
LLaDA & 64 & 4.15 & 4.38 & 6.87 & 61.78 & 2.62 & $+0.24$ & $+2.49$ & $+2.73\,[0.18, 5.57]$\\
\midrule
Dream & 32 & 3.82 & 2.69 & 6.86 & 29.85 & 2.74 & $-1.13$ & $+4.17$ & $+3.04\,[-0.95, 7.29]$\\
Dream & 64 & 6.42 & 6.34 & 10.50 & 61.67 & 2.66 & $-0.09$ & $+4.17$ & $+4.08\,[0.78, 7.90]$\\
\bottomrule\end{tabular}
\end{table}
\begin{table}[H]
\centering\caption{Net Strict differences at the original response width. Exact problem-level sign flips with Holm adjustment over the six comparisons. The last column repeats the comparison with the extended execution limit, without retuning or reselection.}\label{tab:widthtests}
\footnotesize\setlength{\tabcolsep}{3.5pt}
\begin{tabular}{@{}lrrrrrrr@{}}\toprule
Sample & Cap & Task W/L/T & Draw W/L & pp [95\% CI] & $p$ & Holm & 30 s pp [95\% CI]\\
\midrule
Eval-355 & 32 & 20/10/202 & 128/36 & $+3.24\,[0.97, 5.78]$ & 0.0077 & 0.0309 & $+3.24\,[0.97, 5.78]$\\
Eval-355 & 64 & 22/12/198 & 139/46 & $+3.27\,[1.10, 5.67]$ & 0.0045 & 0.0226 & $+3.31\,[1.14, 5.70]$\\
\midrule
Eval-302 & 32 & 12/10/178 & 75/36 & $+1.61\,[-0.57, 4.08]$ & 0.1958 & 0.4792 & $+1.61\,[-0.57, 4.08]$\\
Eval-302 & 64 & 13/11/176 & 83/43 & $+1.66\,[-0.42, 3.96]$ & 0.1597 & 0.4792 & $+1.70\,[-0.38, 4.00]$\\
\midrule
Transfer-259 & 32 & 23/17/219 & 147/46 & $+4.87\,[1.74, 8.20]$ & 0.0033 & 0.0195 & $+4.87\,[1.74, 8.20]$\\
Transfer-259 & 64 & 33/35/191 & 167/122 & $+2.17\,[-1.30, 5.69]$ & 0.2438 & 0.4792 & $+2.17\,[-1.30, 5.69]$\\
\bottomrule\end{tabular}
\end{table}

Changing the step budget changes both the probability of reaching a useful edit and the loss from shortening the retry. We difference the two net effects within each paired draw before resampling. The interactions and model breakdowns are descriptive. A larger relative gain at the original width can coexist with a lower absolute success rate when both policies degrade.

\subsection{Execution limits and accelerator use}
\begin{table}[H]
\centering\caption{Resource review at 30 seconds. Strict differences in pp and pointwise 95\% intervals after reapplying stopping to both arms.}\label{tab:slowD}
\small\setlength{\tabcolsep}{5pt}
\begin{tabular}{@{}lrrr@{}}\toprule
Slice & P2 vs. G32 & Primary vs. G32 & Multi-G32 vs. P2\\
\midrule
Eval-355 & $+3.06\,[0.61, 5.78]$ & $+3.06\,[0.61, 5.78]$ & $-0.99\,[-3.84, 1.73]$\\
Eval-302 & $+2.28\,[-0.21, 5.04]$ & $+2.28\,[-0.21, 5.04]$ & $-0.50\,[-3.48, 2.34]$\\
Transfer-259 & $-0.19\,[-3.33, 2.90]$ & $+0.63\,[-1.45, 2.70]$ & $+3.96\,[0.72, 7.24]$\\
Transfer-233 & $-0.75\,[-4.13, 2.58]$ & $+0.16\,[-1.98, 2.41]$ & $+4.51\,[0.91, 8.10]$\\
Transfer-73 & $-1.88\,[-9.93, 6.16]$ & $-0.51\,[-3.77, 3.25]$ & $+6.68\,[-1.71, 15.07]$\\
\bottomrule\end{tabular}
\end{table}
The primary CPU limit is six seconds. We repeat resource-limited executions with a 30-second limit and apply the public stopping rule anew. The same chosen program must pass both suites. Inputs, lists and noise streams stay fixed.

\begin{table}[H]
\centering\caption{Recorded resource use by experiment and model. GPU models have 80 GB in Default mode. A dash denotes an unrecorded GPU type. Time sums process durations. Allocation and reservation are maxima in MiB across the listed processes.}\label{tab:hardware}
\footnotesize\setlength{\tabcolsep}{4.5pt}
\begin{tabular}{@{}lllrrrrr@{}}\toprule
Experiment & Checkpoint & GPU & Runs & Seconds & Allocated & Reserved & OOM\\
\midrule
Feedback & Dream-Coder & -- & 1 & 3,703.0 & 16,514 & 20,722 & 0\\
Feedback & Dream & -- & 1 & 1,142.0 & 17,234 & 25,222 & 0\\
Feedback & LLaDA & -- & 1 & 1,894.0 & 17,698 & 23,782 & 0\\
\midrule
Fixed priority & Dream & A100 & 1 & 651.9 & 16,950 & 21,072 & 0\\
Fixed priority & LLaDA & A100 & 1 & 1,136.6 & 17,269 & 22,760 & 0\\
\midrule
Joint logits & Dream-Coder & A100 & 2 & 1,004.5 & 15,170 & 16,328 & 0\\
Joint logits & Dream & A100 & 1 & 118.7 & 14,926 & 15,790 & 0\\
Joint logits & LLaDA & A100 & 1 & 324.6 & 15,631 & 16,980 & 0\\
\midrule
Original width & Dream-Coder & A100 & 2 & 25,252.4 & 16,842 & 24,972 & 0\\
Original width & Dream & A100 & 1 & 13,188.2 & 17,046 & 21,746 & 0\\
Original width & LLaDA & A100/A800 & 4 & 24,896.7 & 17,354 & 21,774 & 0\\
\midrule
Paired controls & Dream-Coder & A100 & 1 & 13,649.1 & 17,845 & 21,186 & 0\\
Paired controls & Dream & A800 & 1 & 5,123.0 & 17,620 & 22,822 & 0\\
Paired controls & LLaDA & A100 & 1 & 7,367.3 & 18,302 & 29,272 & 0\\
\midrule
Paired retries & Dream-Coder & A100/A800 & 2 & 9,566.5 & 16,470 & 23,762 & 0\\
Paired retries & Dream & A800 & 1 & 2,792.1 & 16,739 & 21,038 & 0\\
Paired retries & LLaDA & A100 & 1 & 5,171.0 & 17,424 & 23,454 & 0\\
\midrule
Priority grid & Dream & A100 & 1 & 154.5 & 15,756 & 18,352 & 0\\
Priority grid & LLaDA & A100 & 1 & 203.9 & 16,521 & 20,068 & 0\\
\midrule
Remasking & Dream-Coder & A100 & 2 & 2,355.9 & 17,897 & 31,076 & 0\\
Remasking & Dream & A100 & 1 & 1,003.2 & 17,625 & 23,686 & 0\\
Remasking & LLaDA & A100 & 1 & 1,846.0 & 18,795 & 28,852 & 0\\
\midrule
Token alignment & Dream-Coder & A100/A800 & 4 & 5,679.3 & 17,132 & 20,428 & 0\\
\bottomrule\end{tabular}
\end{table}
The 33 logged processes sum to 128,224.5 seconds and 0 out-of-memory events. Parallel processes contribute separately. Totals include partial runs with a recorded duration. They exclude pre-existing checkpoint generation, including the learned comparison, and CPU-only extraction, scoring and statistical work. The typesetting bundle includes process-level costs without machine identifiers or calendar times.

\end{document}